%% file: main.tex
\documentclass[10pt,twocolumn,letterpaper]{article}

\usepackage{colortbl}

\usepackage[pagenumbers]{cvpr}


\usepackage{cuted}
\usepackage{caption}
\usepackage{svg} 

\definecolor{cvprblue}{rgb}{0.21,0.49,0.74}
\usepackage[pagebackref,breaklinks,colorlinks,allcolors=cvprblue]{hyperref}

\def\confName{CVPR}
\def\confYear{2027}

\title{Fast Cross-Domain Image Composition via One-Step Inversion}

\author{
Sunghyun Kim$^1$ \quad Sangbeom Han$^1$ \quad Minsik Lee$^{1,2}$\thanks{Corresponding author} \\
$^1$Department of Electrical and Electronic Engineering, Hanyang University \\
$^2$School of Electrical Engineering, Hanyang University ERICA
}

\usepackage{xspace}
\newcommand{\method}{ASAP\xspace}

\begin{document}
\maketitle
% Performance Comparison Figure

% Performance Comparison Figure
\begin{strip}
    \centering
    \includegraphics[
        width=1\textwidth
    ]{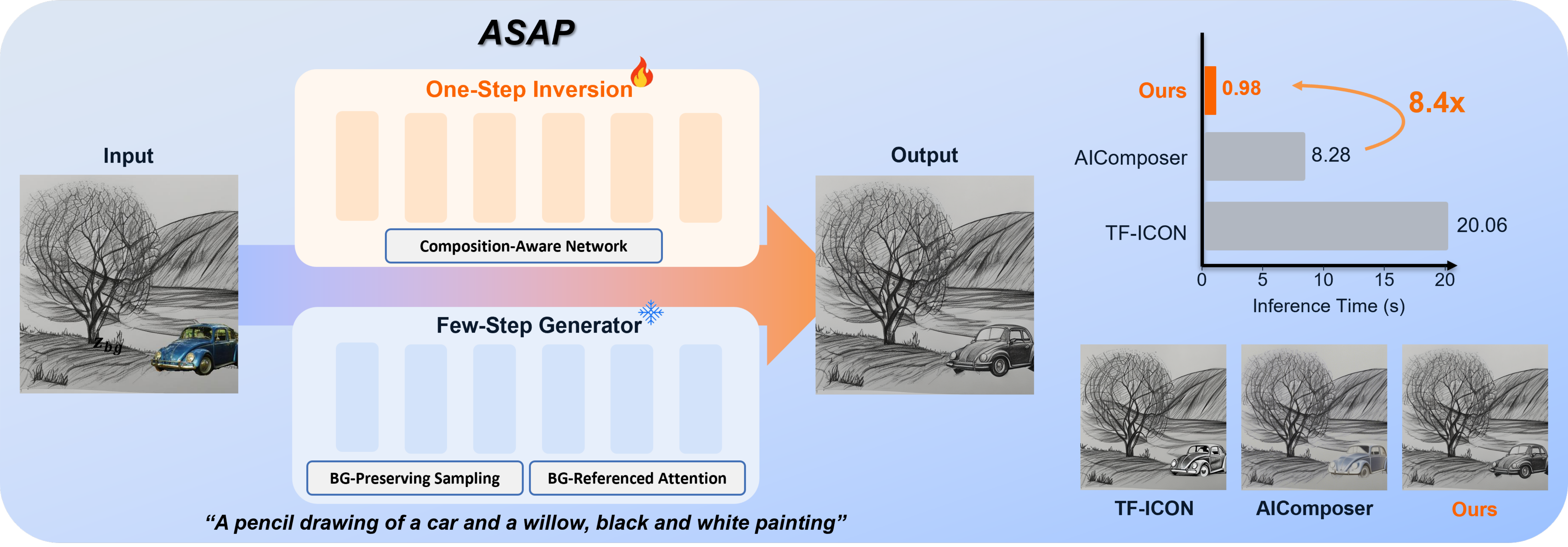}

    \captionsetup{hypcap=false}
    \captionof{figure}{
        \textbf{Overview of ASAP.}
    Left: One-step inversion model predicts a task-specific
    initial latent from a composite image, which is then processed
    by a frozen few-step generator with background-preserving sampling
    and background-referenced attention.
    Right: Inference time and qualitative comparisons with existing methods.
    Our method achieves fast cross-domain composition in 0.98 seconds
    }
    \vspace{-2mm}
    \captionsetup{hypcap=true}
    \label{fig:performance_comparison}
\end{strip}

\input{sec/0_abstract}

\input{sec/1_intro}
\input{sec/2_related_work}
\input{sec/3_method}

\input{sec/4_experiments}

\input{sec/5_conclusion}

% \input{sec/6_llm_usage_statement}

{
    \small
    \bibliographystyle{ieeenat_fullname}
    \bibliography{main}
}

% Supplementary
\clearpage
\input{X_suppl}

\end{document}

%% file: sec/0_abstract.tex
\begin{abstract}

Cross-domain image composition inserts an object into a background image of a different visual domain to form a composite image, requiring the object to adapt to the style of the background while preserving its identity and the original background content.
In this area, diffusion-based methods have been proposed to leverage the remarkable generative capabilities of diffusion models.
However, these approaches incur high inference costs due to iterative inversion or multi-step generation.
To address these issues, we propose f\textbf{AS}t cross-dom\textbf{A}in com\textbf{P}osition via one-step inversion (\textbf{ASAP}), a framework in which a one-step inversion model maps the composite image to a task-specific initial latent, enabling a frozen few-step generator to produce a harmonized result.
The inversion network takes a foreground mask as an additional input and incorporates DINOv2 foreground features through a spatially masked cross-attention branch.
To train this model, we construct synthetic pairs using differently stylized variants of the same scene as references. 
We supervise the network with reconstruction and foreground feature losses, along with Gaussian moment regularization.
At inference, we apply blended sampling and training-free attention injection of background into the generator to effectively handle substantial domain discrepancies.
Experiments demonstrate the effectiveness and efficiency of \method, achieving state-of-the-art or competitive performance with at least an 8.4$\times$ speedup over existing image composition methods and an inference time of \textbf{0.98s}.
\end{abstract}
\vspace{-5mm}

%% file: sec/1_intro.tex
\section{Introduction}
\label{sec:introduction}

Image composition integrates a foreground object into a background image while preserving the foreground object's identity and structure, as well as the original content of the background.
Based on the stylistic domain gap, this task can be categorized into two types. 
When the domain gap is small, it primarily focuses on ensuring seamless boundary transitions while preserving the foreground's identity and structure, without the need of style adaptation.
In contrast, with a large domain gap, it presents additional challenges, as directly pasting an object often introduces stylistic inconsistencies.
The latter type is termed cross-domain composition, which requires adapting the foreground appearance to the background style while preserving the object's identity and structure. 
Successful composition therefore requires balancing foreground fidelity, background preservation, and foreground-background style consistency.

Pretrained diffusion models provide a powerful generative prior for cross-domain composition.
To leverage these priors, existing methods~\cite{lu2023tf,pham2024tale,wang2024primecomposer,li2025aicomposer,chen2026zero} often rely on iterative diffusion inversion~\cite{song2020denoising,garibi2024renoise,samuel2025lightning} to initialize generation, combined with latent manipulation or attention-based control.
However, these methods can introduce substantial inference costs due to two computationally intensive processes: iterative denoising and diffusion inversion.

The above two issues have been extensively studied in the general diffusion model literature.
To reduce the computational cost of denoising, recent few-step generators~\cite{salimans2022progressive,meng2023distillation,yin2024dmd,song2023consistency,lu2025simplifying}, such as SANA-Sprint~\cite{chen2025sana}, have significantly reduced the number of sampling steps through diffusion distillation.
For diffusion inversion, on the other hand, recent methods~\cite{nguyen2025swiftedit,wang2026flashin} have explored learning direct image-to-noise mappings for efficient image reconstruction and editing.
For example, InverFill~\cite{vu2026inverfill} learns a task-specific initialization for few-step inpainting.
Although these approaches demonstrate the effectiveness of learning initial latents, their objectives primarily focus on reconstructing the input image or preserving its unmasked regions.
In contrast, cross-domain composition requires not only preserving the identity and structure of the pasted object but also adapting its appearance to the background domain.
This motivates learning an initial latent specifically suited to cross-domain composition.

In this paper, we propose fASt cross-domAin comPosition via one-step inversion (\textbf{ASAP}), a framework that learns a task-specific initial latent for image composition using a frozen few-step generator.
Built upon SANA-Sprint, \method employs a trainable inversion network that predicts the initial latent from the composite image in a single forward pass.
In addition to this network, we extend the network architecture by introducing a cross-attention branch~\cite{ye2023ip} that incorporates DINOv2~\cite{oquab2023dinov2} foreground features to enhance visual representation learning. To restrict this branch to the foreground region, we further apply foreground query masking.
Unlike reconstruction-oriented inversion, which seeks an initial noise that reproduces a given image, our approach learns a mapping intended to guide the frozen generator toward a composition that retains the foreground content while adapting its appearance to the background style.
The predicted latent provides a task-specific starting point for the frozen generator, enabling few-step generation following one-step inversion.

% Training
To train this mapping, we construct synthetic style-paired data by generating stylistic variants of the same source image using a style transfer model~\cite{wang2024instantstyle}. 
Each training pair consists of a composite image combining foreground and background regions from different stylistic variants, and a reconstruction reference in which the foreground style is aligned with the background. 
We train the inversion network by supervising the frozen generator's one-step output through latent reconstruction against the reconstruction reference. 
We complement this task-specific supervision with foreground feature losses~\cite{tumanyan2022splicing} for structural preservation and appearance alignment, together with Gaussian moment regularization~\cite{hwang2026moment} of the predicted initial latent.

However, we found that the inversion model tends to show slight degradation in background content and style consistency under extreme domain discrepancies, such as pencil sketches.
% Inference
To tackle these challenges, we reuse the predicted initial latent to construct timestep-aligned background references without additional background inversion during inference.
Building on latent blending~\cite{avrahami2023blended}, we use these references to mitigate unintended background changes during few-step generation.
Furthermore, we improve foreground-background style consistency with training-free background-referenced linear attention, inspired by prior attention-based style injection~\cite{chung2024style,chen2026zero}.
It injects key--value derived from a noised background reference into the linear self-attention layers of SANA-Sprint.

% Experiments Performance
Experiments on two cross-domain composition benchmarks demonstrate \method's effectiveness and efficiency.
On the TF-ICON cross-domain subset, \method achieves the best performance in three of four metrics (LPIPS, CSD, and CLIP-T) among competing methods.
On the extended benchmark, \method achieves competitive LPIPS and CSD and the highest CLIP-T, while requiring 0.98\,s per image, approximately $8.4\times$ faster than AIComposer~\cite{li2025aicomposer}.

% contribution
Our contributions are summarized as follows:
\begin{itemize}
    \item We develop a composition-aware one-step inversion framework that predicts initial latents for cross-domain image composition using a frozen few-step generator.
 
    \item We train the one-step inversion network without ground-truth noise by supervising the output of the frozen generator on synthetic style-paired data, and combine it with background-preserving sampling that requires no separate background inversion.
 
    \item We demonstrate fast cross-domain composition with competitive style consistency via one-step inversion and few-step generation. Furthermore, we analyze the trade-off between foreground preservation and style adaptation.
\end{itemize}

%% file: sec/2_related_work.tex
\section{Related Work}
\label{sec:related_work}

\begin{figure*}[t]
    \centering
    \includegraphics[width=\textwidth]{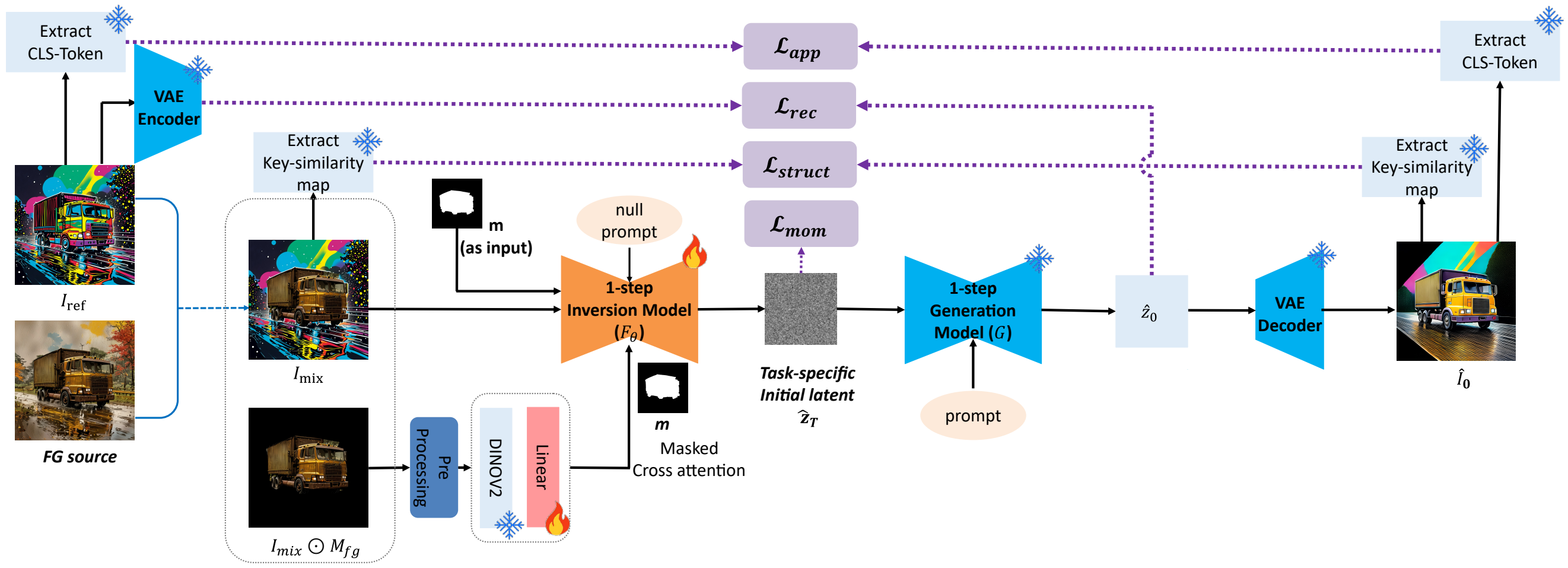}
    \caption{Overview of the proposed training framework.}
    \vspace{-2mm}
    \label{fig:overview}
\end{figure*}

\subsection{Image Harmonization and Cross-Domain Composition}

Image harmonization aims to adjust the appearance of a pasted foreground to match the background, while painterly harmonization adapts photographic objects to the artistic style of the background. 
Without paired ground truth, PHDNet~\cite{cao2023painterly} and PHDiffusion~\cite{lu2023painterly} use style and content losses to guide harmonization. 
ArtoPIH~\cite{niu2024painterly} uses the styles of similar objects in paintings to supervise foreground harmonization, whereas FreePIH~\cite{li2024freepih} iteratively optimizes foreground latents with a frozen diffusion model.
These methods share a common principle with an earlier work, iHarmony4~\cite{cong2020dovenet}.
To enable supervised learning, iHarmony4 constructs composite images by altering the foreground appearance of real images, using the original images as ground-truth targets. 
Inspired by this approach, we construct a training dataset for supervised cross-domain composition.

Cross-domain image composition aims to integrate a foreground object into a background image of a different visual domain while preserving object identity and achieving stylistic consistency.
Recent training-free methods leverage pretrained diffusion models for this task.
For instance, TF-ICON~\cite{lu2023tf} combines inverted foreground and background latents and injects composite self-attention maps to guide image composition.
PrimeComposer~\cite{wang2024primecomposer} introduces attention steering and region-constrained cross-attention to improve foreground generation and compositional coherence.
Unlike attention-based methods, TALE~\cite{pham2024tale} directly manipulates diffusion latents through adaptive latent manipulation and energy-guided optimization to enhance identity preservation and style adaptation.
In contrast to these training-free methods, AIComposer~\cite{li2025aicomposer} trains a lightweight network combining foreground and background CLIP~\cite{radford2021learning} features for cross-attention guidance.
Insert In Style~\cite{chittersu2025insert} separately learns identity and style conditioning branches for composition.
However, among these approaches, inversion-based methods still incur computational overhead from iterative inversion and multi-step denoising.
To overcome this limitation, we train a one-step inversion network to predict a task-specific initial latent for a frozen few-step generator.

\subsection{Diffusion Inversion and Few-Step Generation}

Diffusion inversion seeks the initial noise from which a pretrained diffusion model reconstructs a given image.
As a representative method, DDIM inversion~\cite{song2020denoising} approximately reverses deterministic sampling. 
Null-text Inversion~\cite{mokady2023null} and EDICT~\cite{wallace2023edict} further improve reconstruction through per-image optimization and coupled invertible updates, respectively, at the cost of additional computation.

Meanwhile, several methods have been proposed to reduce the number of sampling steps required by diffusion models.
Among these methods, diffusion distillation~\cite{salimans2022progressive,meng2023distillation,yin2024dmd,song2023consistency, lu2025simplifying} reduces sampling to a few steps by distilling a teacher model; SANA-Sprint~\cite{chen2025sana}, for instance, distills SANA~\cite{xie2024sana} into a generator that operates with one to four steps.
Such generators use only a few large sampling steps, making step-by-step inversion methods such as DDIM inversion inaccurate. ReNoise~\cite{garibi2024renoise} iteratively renoises and averages predictions at each inversion step, and GNRI~\cite{samuel2025lightning} solves each step as a root-finding problem with Newton--Raphson iterations; both improve inversion accuracy through additional iterative computation.

Alternatively, recent works train an inversion network that predicts the noise inputs of a few-step generator in one or a few forward passes.
For instance, TurboEdit~\cite{wu2024turboedit} trains such a network, initialized from a few-step generator, to predict the noise injected at each sampling step, while SwiftEdit~\cite{nguyen2025swiftedit} and FlashIn~\cite{wang2026flashin} predict the noise from the image in a single forward pass.
InverFill~\cite{vu2026inverfill} initializes an inversion network from a one-step generator, such as SANA-Sprint, and trains it on generator-synthesized images using noise- and image-space reconstruction objectives for few-step inpainting.
These methods typically aim to recover a noise latent that allows the generator to reconstruct the input image or preserve its unmasked regions in inpainting scenarios. 
However, our approach differs in its objective and supervision strategy. 
Our model focuses on predicting an initial latent that guides the frozen generator toward a harmonized output, where the foreground appearance is adapted to the background style. 
Furthermore, we adopt image-level supervision instead of directly supervising the predicted noise since our training datasets are synthesized using a separate style-transfer model~\cite{wang2024instantstyle} rather than the generator itself.

\begin{figure}[t]
    \centering
    \setlength{\tabcolsep}{1pt}
    \begin{tabular}{@{}cccc@{}}
        \scriptsize Content &
        \scriptsize Variant 1 &
        \scriptsize Variant 2 &
        \scriptsize Variant 3 \\[2pt]

        \includegraphics[width=0.235\columnwidth]{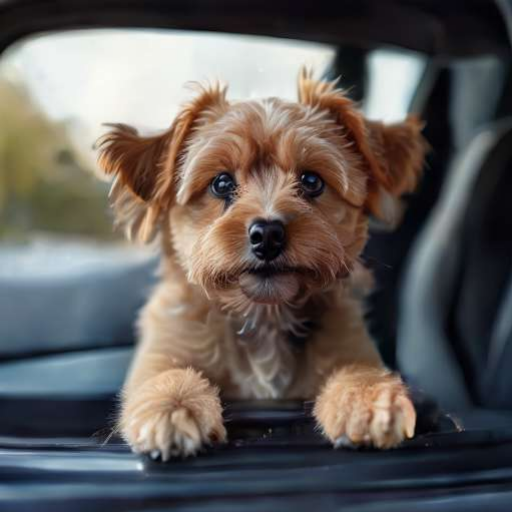} &
        \includegraphics[width=0.235\columnwidth]{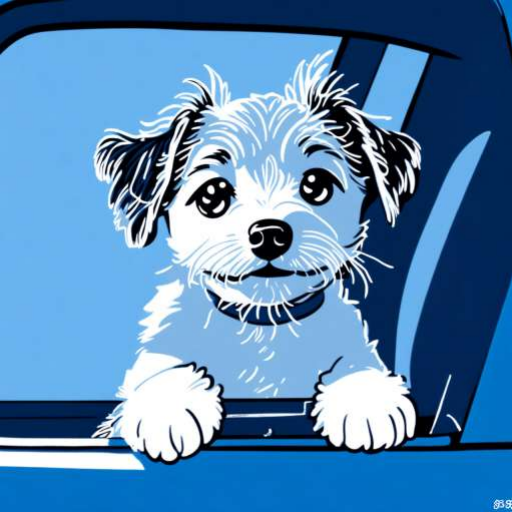} &
        \includegraphics[width=0.235\columnwidth]{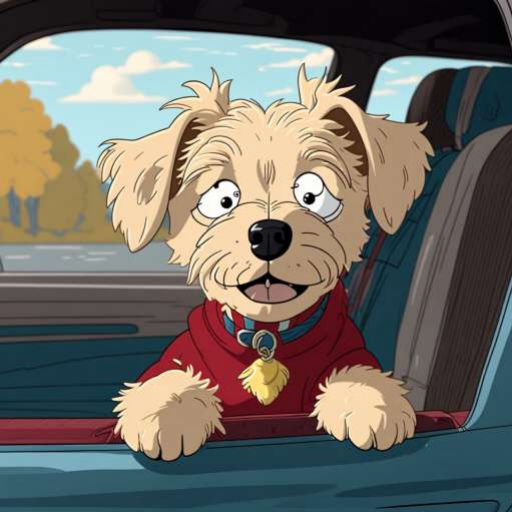} &
        \includegraphics[width=0.235\columnwidth]{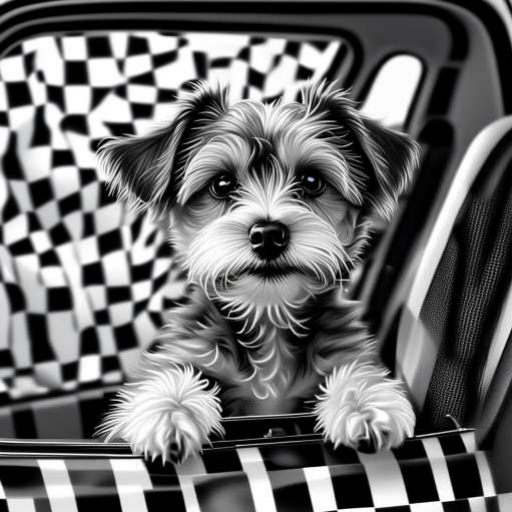} \\[5pt]

        \scriptsize FG source &
        \scriptsize BG source &
        \scriptsize FG mask &
        \scriptsize Composite image \\[2pt]

        \includegraphics[width=0.235\columnwidth]{figures/data_comp/42628_b_72_compressed.pdf} &
        \includegraphics[width=0.235\columnwidth]{figures/data_comp/42628_b_87_compressed.pdf} &
        \includegraphics[width=0.235\columnwidth]{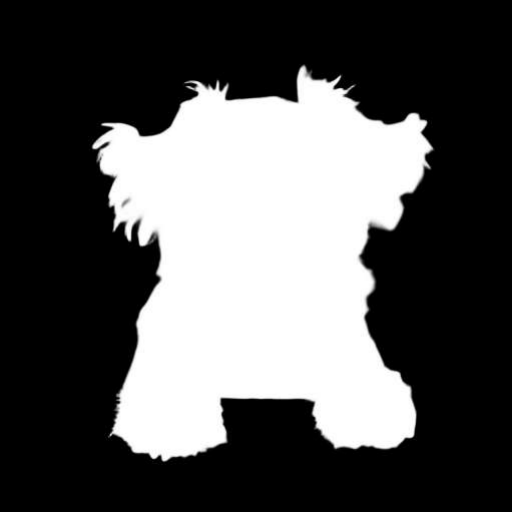} &
        \includegraphics[width=0.235\columnwidth]{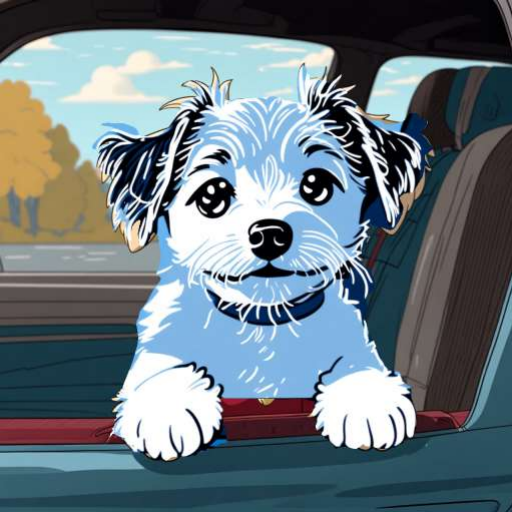}
    \end{tabular}
    \caption{
        Synthetic training pair construction.
        Top: a content image and its three stylistic variants.
        Bottom: the foreground and background sources are combined using the foreground mask to construct the composite image.
        The background source also serves as the reconstruction reference during training.
    }
    \vspace{-2mm}
    \label{fig:synthetic_style_pairs}
\end{figure}

%% file: sec/3_method.tex
\section{Method}
\label{sec:method}
We address cross-domain image composition, where the object and the background come from different visual domains.
Given a background image $I_{\mathrm{bg}}$, a source image $I_{\mathrm{src}}$ with an object segmentation mask $M_{\mathrm{src}}$, a bounding-box mask $M_{\mathrm{box}}$ specifying the target placement, and a text prompt $p$ describing the scene, we first construct a composite image following prior methods~\cite{lu2023tf,li2025aicomposer,chen2026zero}.
Specifically, we extract the source object using $M_{\mathrm{src}}$ and resize and place it according to $M_{\mathrm{box}}$.
This produces a foreground image $I_{\mathrm{fg}}$ and a mask $M_{\mathrm{fg}}$ indicating the region occupied by the placed object.
The composite image is defined as

\begin{equation}
    I_{\mathrm{mix}}
    =
    M_{\mathrm{fg}}\odot I_{\mathrm{fg}}
    +
    (1-M_{\mathrm{fg}})\odot I_{\mathrm{bg}},
    \label{eq:initial_composite}
\end{equation}
where $\odot$ denotes element-wise multiplication.

We build our framework upon SANA-Sprint~\cite{chen2025sana}, a pretrained few-step generator.
Using a variational auto-encoder (VAE)~\cite{kingma2013vae} encoder $\mathcal{E}$, we encode the composite image as $z_{\mathrm{mix}}=\mathcal{E}(I_{\mathrm{mix}})$.
We also extract DINOv2~\cite{oquab2023dinov2} foreground features $d_{\mathrm{fg}}$ from the $M_{\mathrm{fg}}$-defined foreground crop of $I_{\mathrm{mix}}$.
Given these inputs, our inversion network $F_{\theta}$ predicts a task-specific initial latent $\hat{z}_T$ in a single forward pass. 
During training, the frozen generator $G$ produces the clean latent $\hat{z}_0$ from $\hat{z}_T$ in one step, conditioned on the text prompt $p$, as illustrated in \cref{fig:overview}.
During inference, the same generator performs few-step sampling from $\hat{z}_T$.

We first describe synthetic cross-domain training pair construction (\cref{sec:method_data}), mask-guided one-step inversion (\cref{sec:method_inversion}), and training objectives (\cref{sec:method_objective}).
We then present background-preserving sampling and background-referenced linear attention as inference strategies (\cref{sec:method_sampling}).

\subsection{Synthetic Cross-Domain Training Pairs}
\label{sec:method_data}

To train the inversion network, we construct synthetic training pairs. 
First, we generate content images using SANA-Sprint~\cite{chen2025sana} with COCO captions~\cite{chen2015microsoft} as text prompts. 
These images serve as the basis for the synthetic training dataset. 
Second, we transform these images into various styles using InstantStyle-Plus~\cite{wang2024instantstyle}.
In practice, we create three style variants for each content image by randomly selecting 106 distinct style-reference images provided by InstantStyle-Plus, considering the trade-off between dataset size and training cost. 
Third, we randomly select two stylistic variants derived from the same content image, assigning one as the foreground source and the other as the background source.
We then combine them to construct a composite image for training the inversion network.
This approach can introduce more severe style inconsistencies.

Specifically, we extract a salient object mask from the original content image using~\cite{li2024size} and use it as the foreground mask.
We take the masked foreground region from the foreground source and the remaining region from the background source.
The resulting composite image serves as the input to the inversion network, while the background source serves as the reconstruction reference $I_{\mathrm{ref}}$.
Since both variants are derived from the same content image, the background source contains the corresponding foreground object rendered in the background style, making it a suitable reconstruction reference for the cross-domain composition task.
Thus, each training sample consists of the composite image constructed according to \cref{eq:initial_composite}, the foreground mask, the background source as the reconstruction reference, and the original COCO caption as the text prompt.

\begin{figure}[t]
    \centering
    \begin{minipage}[t]{0.24\columnwidth}
        \centering
        \scriptsize\textbf{Composite Image}\par\vspace{3pt}
        \includegraphics[width=\linewidth]{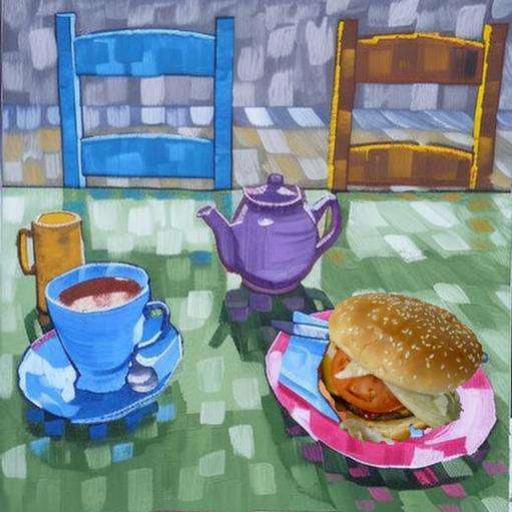}
    \end{minipage}\hfill
    \begin{minipage}[t]{0.24\columnwidth}
        \centering
        \scriptsize\textbf{FG Mask}\par\vspace{3pt}
        \includegraphics[width=\linewidth]{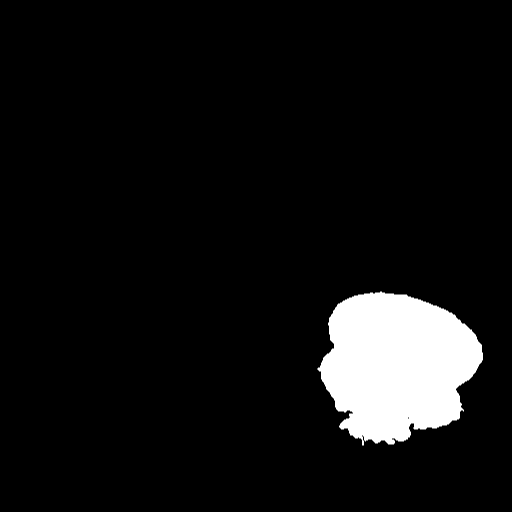}
    \end{minipage}\hfill
    \begin{minipage}[t]{0.24\columnwidth}
        \centering
        \scriptsize\textbf{w/o ${\mathcal L}_{\mathrm{struct}}$}\par\vspace{3pt}
        \includegraphics[width=\linewidth]{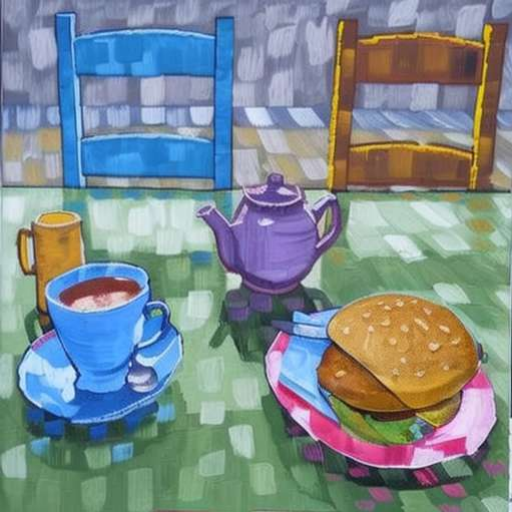}
    \end{minipage}\hfill
    \begin{minipage}[t]{0.24\columnwidth}
        \centering
        \scriptsize\textbf{w/ ${\mathcal L}_{\mathrm{struct}}$}\par\vspace{3pt}
        \includegraphics[width=\linewidth]{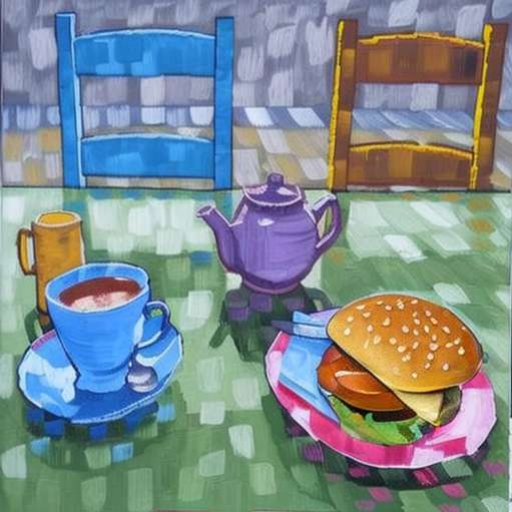}
    \end{minipage}

    \caption{
        \textbf{Effect of foreground structural supervision.}
        In this sample, self-similarity supervision better
        preserves the structure of the burger patty.
    }
    \vspace{-2mm}

    \label{fig:fg_structure_ablation}
\end{figure}

\subsection{Mask-Guided One-Step Inversion}
\label{sec:method_inversion}

To adapt one-step inversion to image composition, we aim to predict a task-specific initial latent. 
Unlike conventional one-step inversion models, our model requires not only the preservation of the foreground identity and structure but also its style transformation in a cross-domain composition task.
We therefore adapt the one-step inversion framework to this task by incorporating a latent-resolution foreground mask $m$, obtained through nearest-neighbor downsampling, for spatial guidance and foreground visual features through spatially masked cross-attention that restricts their direct contribution to foreground queries.

The complete inversion mapping $F_\theta$ consists of a trainable inversion transformer $f_\theta$ and a deterministic conversion of its output into the initial latent $\hat{z}_T$. We initialize $f_\theta$ with the architecture and pretrained weights of SANA-Sprint~\cite{chen2025sana} and train it on the synthetic training pairs
described in \cref{sec:method_data}. We incorporate $m$ into the input embedding as $h_{\mathrm{in}} = P_z(z_{\mathrm{mix}}) + P_m(m)$, where $P_z$ denotes the original latent projection and $P_m$ is a trainable, zero-initialized mask projection. 
To obtain foreground features from the inserted object as it appears in the composite image, we extract an object-centric crop from $I_{\mathrm{mix}}$ after foreground resizing and placement~\cite{chen2024anydoor} and encode it with DINOv2 to obtain $d_{\mathrm{fg}}$.
Building on the decoupled cross-attention architecture of IP-Adapter~\cite{ye2023ip}, we apply separate key and value projections to the null-prompt embeddings and foreground features $d_{\mathrm{fg}}$.
To inject foreground features selectively into foreground queries while preventing their direct injection into background queries, we align the foreground mask with the query tokens and apply spatial masking only to the image-conditioning branch.
The resulting cross-attention is formulated as
\begin{equation}
\begin{aligned}
A_{\mathrm{cross}} = P_o \big(
&\operatorname{Attn}(Q,K_{\varnothing},V_{\varnothing}) \\
&+ \lambda_{\mathrm{ip}}\,m_q \odot
\operatorname{Attn}(Q,K_{\mathrm{fg}},V_{\mathrm{fg}})
\big).
\end{aligned}
\label{eq:masked_cross_attention}
\end{equation}
Here, $Q$ denotes the queries computed in the cross-attention layers of the inversion transformer processing $z_{\mathrm{mix}}$, while $(K_{\varnothing}, V_{\varnothing})$ and $(K_{\mathrm{fg}}, V_{\mathrm{fg}})$ are the keys and values derived from null-prompt embeddings and foreground features $d_{\mathrm{fg}}$, respectively.
$m$ is aligned with the cross-attention queries to obtain $m_q \in \mathbb{R}^{N_q \times 1}$, where $N_q$ denotes the number of query tokens.
Here, $\lambda_{\mathrm{ip}}$ is the image-conditioning scale, and $P_o$ denotes the output projection.
Conditioned on the foreground-aware conditioning ($m$, $d_{\mathrm{fg}}$), the inversion transformer $f_\theta$ produces an output that is converted into the task-specific initial latent $\hat{z}_T$.

We evaluate the inversion transformer $f_\theta$ at the flow matching timestep $t_{\mathrm{FM}}=0$, corresponding to the clean endpoint, with the composite latent $z_{\mathrm{mix}}$ and foreground conditioning $(m,d_{\mathrm{fg}})$. A single forward pass of $f_\theta$ produces $r_\theta=f_\theta(z_{\mathrm{mix}},t_{\mathrm{FM}};m,d_{\mathrm{fg}})$. Using the Flow Matching-to-TrigFlow conversion of SANA-Sprint~\cite{chen2025sana}, the corresponding normalized noise endpoint is estimated as $z_{\mathrm{mix}}+r_\theta$. We then construct the initial latent at the generator's starting timestep $t_{\max}$ as
\begin{equation}
\begin{aligned}
    \hat{z}_T
    &= F_\theta(z_{\mathrm{mix}}, m, d_{\mathrm{fg}}) \\
    &= \cos(t_{\max})z_{\mathrm{mix}}
    + \sin(t_{\max})(z_{\mathrm{mix}}+r_\theta).
\end{aligned}
\label{eq:initial_latent}
\end{equation}
As the initial sampling timestep of SANA-Sprint is close to $\pi/2$, the predicted initial latent approximately satisfies $\hat{z}_T\approx z_{\mathrm{mix}}+r_\theta$.

\begin{figure}[t]
    \centering
    \includegraphics[width=\columnwidth]{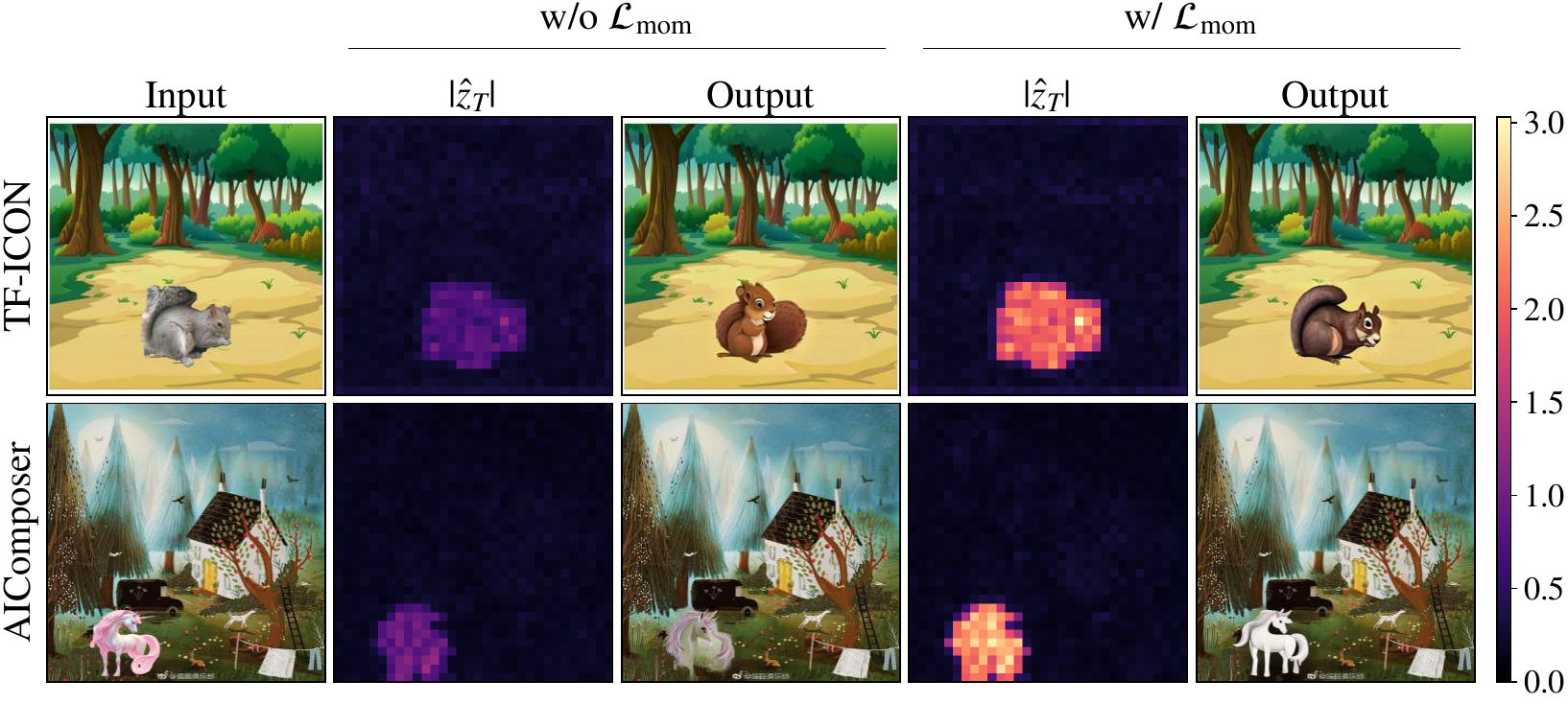}
    \caption{
        Effect of Gaussian moment regularization on the predicted initial composition latent $\hat{z}_T$.
        We visualize the channel-wise mean absolute amplitude $|\hat{z}_T|$ and the corresponding generated outputs with and without moment regularization on examples from TF-ICON and AIComposer.
    }
    \vspace{-2mm}
    \label{fig:moment_amplitude_2row_interleave}
\end{figure}

\begin{table*}[t]
    \centering
    \caption{
    Quantitative comparison on the TF-ICON cross-domain subset and the extended cross-domain benchmark.
    Time denotes the average inference time per image on the extended benchmark, measured on a single NVIDIA RTX 3090 GPU.
    The best and second-best results are denoted in \textbf{bold} and \underline{underlined}, respectively.
}
    \label{tab:quantitative_comparison}

    \renewcommand{\arraystretch}{1.15}
    \small

    \resizebox{\textwidth}{!}{%

    \begin{tabular}{l c cccc cccc}

        \toprule

        & 
        & \multicolumn{4}{c}{TF-ICON Cross-Domain}
        & \multicolumn{4}{c}{Extended Cross-Domain} 
        \\
        \cmidrule(lr){3-6}
        \cmidrule(lr){7-10}

        Method
        & Time (s)$\downarrow$
        & LPIPS$\downarrow$
        & CSD$\uparrow$
        & PSNR$\uparrow$
        & CLIP-T$\uparrow$
        & LPIPS$\downarrow$
        & CSD$\uparrow$
        & PSNR$\uparrow$
        & CLIP-T$\uparrow$ \\

        \midrule

        Blended Latent Diffusion~\cite{avrahami2023blended}
        & 10.64
        & 0.6664
        & \underline{0.5165}
        & \underline{31.75}
        & 31.07 
        & 0.6732
        & 0.4863
        & \underline{29.31}
        & 25.80
        \\

        Paint by Example~\cite{yang2023paint}
        & \underline{4.83}
        & 0.5155
        & 0.3631
        & 27.27
        & 32.74 
        & 0.5088
        & 0.3802
        & 24.94
        & 28.38
        \\

        AnyDoor~\cite{chen2024anydoor}
        & 13.22
        & 0.5888
        & 0.2560
        & 29.12
        & \underline{33.04} 
        & 0.5939
        & 0.2851
        & 27.95
        & 28.96
        \\

        TF-ICON~\cite{lu2023tf}
        & 20.06
        & 0.5949
        & 0.4684
        & 25.06
        & 32.88 
        & 0.6077
        & 0.4155
        & 23.55
        & 28.51
        \\

        AIComposer~\cite{li2025aicomposer}
        & 8.28
        & \underline{0.4664}
        & 0.4840
        & \textbf{32.37}
        & 32.58 
        & \textbf{0.4351}
        & \textbf{0.5116}
        & \textbf{29.32}
        & \underline{29.08}
        \\

        \rowcolor{blue!7}
        \textbf{Ours}
        & \textbf{0.98}
        & \textbf{0.4524}
        & \textbf{0.5371}
        & 31.36
        & \textbf{33.59} 
        & \underline{0.4445}
        & \underline{0.5065}
        & 28.51
        & \textbf{29.70}
        \\

        \bottomrule

    \end{tabular}%
    }
    \vspace{-2mm}
\end{table*}

\subsection{Training Objectives}
\label{sec:method_objective}

We train the inversion network using reconstruction and foreground feature losses to guide the generated output, together with Gaussian moment regularization on the predicted initial latent.

\vspace{-1em}
\paragraph{Reconstruction Loss.}

To guide the generated image toward the background style, we apply the latent reconstruction loss.
Rather than reconstructing the composite image, we supervise the clean latent $\hat{z}_0$ using the background-style reconstruction reference $z_{\mathrm{ref}}=\mathcal{E}(I_{\mathrm{ref}})$:
\begin{equation}
    \mathcal{L}_{\mathrm{rec}}
    =
    \left\|
        \hat{z}_0-z_{\mathrm{ref}}
    \right\|_2^2.
    \label{eq:reconstruction_loss}
\end{equation}

\paragraph{Foreground Feature Loss.}

Although reconstruction supervision encourages the generated output to match the background-style reference, the reference may differ structurally from the inserted foreground.
To preserve foreground structure while encouraging appearance alignment, we adopt the feature-based objectives of Splice~\cite{tumanyan2022splicing} using DINOv2~\cite{oquab2023dinov2}, and apply them restrictively to the foreground bounding-box regions.
Specifically, we decode $\hat{z}_0$ into $\hat{I}_0$ by the VAE decoder and extract DINOv2 features from the foreground crops of $\hat{I}_0$, $I_{\mathrm{mix}}$, and $I_{\mathrm{ref}}$.

For structural supervision, we compare the key-feature self-similarity~\cite{tumanyan2022splicing} of the generated foreground with that of the composite image:
\begin{equation}
    \mathcal{L}_{\mathrm{struct}}
    =
    \left\|
        S(\hat{I}_0) - S(I_{\mathrm{mix}})
    \right\|_F^2,
    \label{eq:struct_loss}
\end{equation}
Here, $S(I) \in \mathbb{R}^{N \times N}$ denotes the self-similarity matrix computed from the foreground crop of image $I$. Its entries are pairwise cosine similarities between the key features of $N$ tokens in the final DINOv2 transformer block.
As illustrated in \cref{fig:fg_structure_ablation}, self-similarity supervision helps preserve the spatial structure of the input foreground.

For appearance supervision, we encourage consistency with the foreground appearance of the reconstruction reference using the CLS-feature loss:
\begin{equation}
    \mathcal{L}_{\mathrm{app}}
    =
    1 -
    \operatorname{cos}
    \left(
        C(\hat{I}_0),
        C(I_{\mathrm{ref}})
    \right),
    \label{eq:appearance_loss}
\end{equation}
where $C(\cdot)$ denotes the final-layer DINOv2 CLS token representation extracted from the foreground crop.

\paragraph{Gaussian Moment Regularization.}

While the reconstruction and foreground feature losses supervise the generated output, they do not directly constrain the statistics of the predicted initial composition latent $\hat{z}_T$.
To align with the frozen generator's Gaussian prior, we adopt Gaussian moment regularization~\cite{vu2026inverfill, hwang2026moment}, applied to $\hat{z}_T$:
\begin{equation}
    \mathcal{L}_{\mathrm{mom}}
    =
    |\mu(\hat{z}_T)|
    +
    |\rho(\hat{z}_T)-1|,
    \label{eq:gaussian_moment_loss}
\end{equation}
where $\mu(\cdot)$ and $\rho(\cdot)$ denote the mean and root-mean-square of the latent elements, respectively.

Although Gaussian moment regularization constrains only the global statistics of $\hat{z}_T$, we observe more foreground-concentrated amplitude responses in $\hat{z}_T$. As shown in \cref{fig:moment_amplitude_2row_interleave}, this behavior is accompanied by reduced foreground distortions in the generated results.

The overall training objective combines the above losses:
\begin{equation}
\resizebox{0.90\columnwidth}{!}{$\displaystyle
    \mathcal{L}_{\mathrm{total}}
    =
    \lambda_{\mathrm{rec}}\mathcal{L}_{\mathrm{rec}}
    +
    \lambda_{\mathrm{struct}}\mathcal{L}_{\mathrm{struct}}
    +
    \lambda_{\mathrm{app}}\mathcal{L}_{\mathrm{app}}
    +
    \lambda_{\mathrm{mom}}\mathcal{L}_{\mathrm{mom}}
$}
\label{eq:total_loss}
\end{equation}

\newcommand{\QualFigCell}[1]{%
    \parbox[c][0.137\textwidth][c]{0.137\textwidth}{%
        \centering
        \includegraphics[width=0.137\textwidth,
                         height=0.137\textwidth,
                         keepaspectratio]{figures/qualitive_figures/#1}%
    }%
}
\newcommand{\QualFigRow}[1]{%
    \QualFigCell{data_comp/#1_compressed.pdf} &%
    \QualFigCell{bld/#1_bld_compressed.pdf} &%
    \QualFigCell{paint_by_example/#1_Paint-by-example_compressed.pdf} &%
    \QualFigCell{anydoor/#1_anydoor_compressed.pdf} &%
    \QualFigCell{tf-icon/#1_tf-icon_compressed.pdf} &%
    \QualFigCell{ai-composer/#1_ai-composer_compressed.pdf} &%
    \QualFigCell{ours/#1_ours_compressed.pdf} \\[2pt]
}
\newcommand{\QualFigHeader}{%
    \shortstack[c]{\textbf{Input}} &%
    \shortstack[c]{\textbf{Blended Latent}\\\textbf{Diffusion}\\\cite{avrahami2023blended}} &%
    \shortstack[c]{\textbf{Paint by}\\\textbf{Example}\\\cite{yang2023paint}} &%
    \shortstack[c]{\textbf{AnyDoor}\\\cite{chen2024anydoor}} &%
    \shortstack[c]{\textbf{TF-ICON}\\\cite{lu2023tf}} &%
    \shortstack[c]{\textbf{AIComposer}\\\cite{li2025aicomposer}} &%
    \shortstack[c]{\textbf{Ours}} \\[3pt]
}
\begin{figure*}[t]
    \centering
    \setlength{\tabcolsep}{1pt}
    \scriptsize
    \begin{tabular}{@{}ccccccc@{}}
        \QualFigHeader
        \QualFigRow{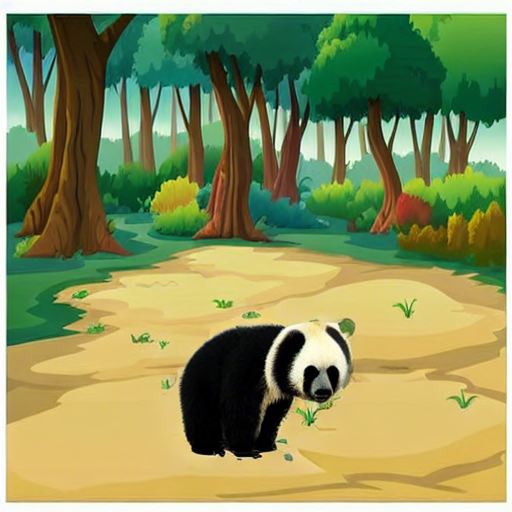}
        \QualFigRow{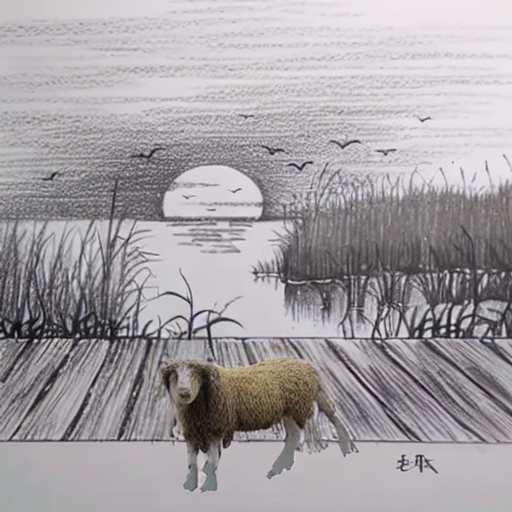}
        \QualFigRow{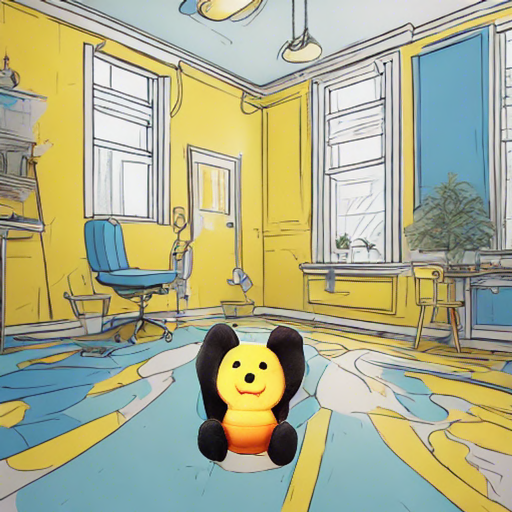}
        \QualFigRow{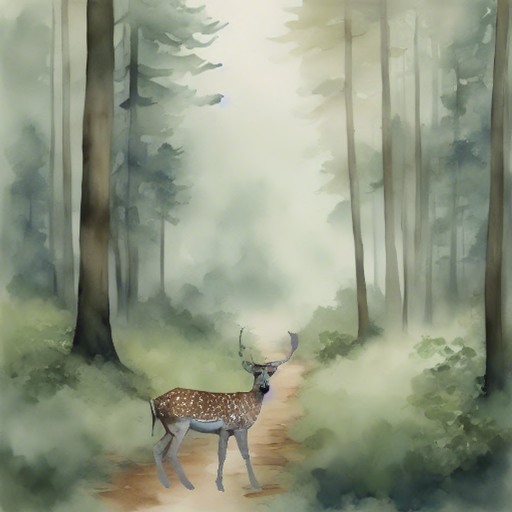}
    \end{tabular}
    \caption{Qualitative comparison on the TF-ICON subset and extended benchmark. The input panel shows the background and its background mask
    (top row), followed by the foreground image and its object mask
    (bottom row).}
    \vspace{-2mm}
    \label{fig:qual_results}
\end{figure*}

\subsection{Inference}
\label{sec:method_sampling}

To preserve background content and encourage foreground-background style consistency, we employ background-preserving sampling and background-referenced linear attention during inference.

\vspace{-1em}
\paragraph{Background-Preserving Sampling.}
During inference, the frozen SANA-Sprint generator performs few-step sampling from the predicted initial composition latent $\hat{z}_T$.
To preserve the background content, we adopt a latent blending strategy based on~\cite{avrahami2023blended}.
We construct a reference trajectory directly from the background latent $z_{\mathrm{bg}}$ of $I_{\mathrm{bg}}$ and $\hat{z}_T$:
\begin{equation}
    z_t^{\mathrm{ref}}
    =
    \cos(t)\,z_{\mathrm{bg}}
    +
    \sin(t)\,\hat{z}_T.
    \label{eq:bg_reference_trajectory}
\end{equation}
For $k=K-1,K-2,\ldots,0$, we blend the generated latent $z_{t_k}^{\mathrm{gen}}$ with the corresponding reference $z_{t_k}^{\mathrm{ref}}$ using a latent-resolution foreground mask $m_{\mathrm{blend}}$:
\begin{equation}
    \resizebox{0.8\columnwidth}{!}{$\displaystyle
        z_{t_k}^{\mathrm{blend}}
        = m_{\mathrm{blend}}\odot z_{t_k}^{\mathrm{gen}}
        + (1-m_{\mathrm{blend}})\odot z_{t_k}^{\mathrm{ref}}.
    $}
    \label{eq:background_blending}
\end{equation}

\vspace{-1em}
\paragraph{Background-Referenced Linear Attention.}
\label{sec:method_attention}

Although the predicted initial composition latent guides foreground appearance toward the background domain, residual style inconsistencies may remain after few-step generation.
To further improve foreground-background style consistency, we incorporate training-free background-referenced linear attention during sampling.
Building on key--value replacement for appearance transfer~\cite{chung2024style,jeong2024visual}, we apply this mechanism to the linear self-attention of SANA-Sprint.
Instead of inverting the background image, we directly construct a time-step aligned background reference as $z_t^{\mathrm{attn}}=\cos(t)z_{\mathrm{bg}}+\sin(t)\epsilon_{\mathrm{ref}}$, where $\epsilon_{\mathrm{ref}}\sim\mathcal{N}(0,\mathbf{I})$ is fixed across timesteps.
At each sampling timestep $t$, we first construct $z_t^{\mathrm{attn}}$ and feed it into the frozen generator to record the key--value statistics from the selected self-attention layers.
We then perform the harmonized-image generation pass at the same timestep $t$, replacing its key--value statistics with the recorded background statistics while retaining the generation queries.
Inspired by late-layer style injection~\cite{chung2024style}, we apply this replacement to the last nine transformer blocks (20th--28th) of SANA-Sprint.

%% file: sec/4_experiments.tex
\section{Experiments}
\label{sec:experiments}

\subsection{Implementation Details}
\label{sec:implementation}

\paragraph{Training.}
We build our framework upon the pretrained SANA-Sprint 0.6B model~\cite{chen2025sana} at a resolution of $1024\times1024$.
We use 53.3K captions from COCO~\cite{chen2015microsoft}, each producing one content image and three stylistic variants.
The inversion transformer is initialized from the SANA-Sprint transformer and adapted with LoRA~\cite{hu2021lora} (rank 64, $\alpha=64$).
Besides the LoRA weights, we train the mask projection, the DINOv2 feature projector, and the image-conditioning branch, while keeping the generator, the VAE, and DINOv2-L/14~\cite{oquab2023dinov2} frozen.
For the model used in the main comparisons, we apply prompt dropout during training, replacing the generator's text prompt with a null prompt with a probability of $0.3$.
We train for 30K iterations using AdamW with a learning rate of $1\times10^{-5}$ and a batch size of one per GPU on eight NVIDIA RTX 3090 GPUs, which takes approximately 30 hours.
The loss weights are set to $\lambda_{\mathrm{rec}}=1$, $\lambda_{\mathrm{struct}}=100$, $\lambda_{\mathrm{app}}=2$, and $\lambda_{\mathrm{mom}}=0.5$.

\vspace{-1em}
\paragraph{Inference.}
During inference, the inversion network predicts the initial latent via one-step inversion, followed by four-step background-preserving sampling.
The final model applies background-referenced linear attention.

\begin{table}[t]
\centering
\caption{Ablation on training objectives.
    All variants evaluated on the extended benchmark.
    }
\label{tab:loss_ablation}

\resizebox{\columnwidth}{!}{%
\begin{tabular}{ccc|ccccc}
\toprule
${\mathcal L}_{\mathrm{struct}}$ &
${\mathcal L}_{\mathrm{app}}$ &
${\mathcal L}_{\mathrm{mom}}$ &
LPIPS$\downarrow$ &
CSD$\uparrow$ &
PSNR$\uparrow$ &
CLIP-T$\uparrow$ \\
\midrule
$ $ & $\checkmark$ & $\checkmark$
& 0.4415 
& 0.4454 
& 28.45
& 29.31 \\

$\checkmark$ & & $\checkmark$
& 0.5032 
& \textbf{0.4976} 
& \textbf{28.47}
& 27.17 \\

$\checkmark$ & $\checkmark$ &
& 0.4652 
& 0.4750 
& 28.37
& 29.14 \\
\midrule
$\checkmark$ & $\checkmark$ & $\checkmark$
& \textbf{0.4316} 
& 0.4479 
& 28.41
& \textbf{29.44} \\
\bottomrule
\end{tabular}%
}
\vspace{-2mm}
\end{table}

We evaluate our method on two cross-domain image composition benchmarks following AIComposer~\cite{li2025aicomposer}. The TF-ICON cross-domain subset contains 95 samples. The extended benchmark includes these 95 samples and 272 additional samples introduced by AIComposer, resulting in 367 samples in total. Each sample contains a background image, a background mask specifying the insertion bounding box, a foreground image, a foreground mask, and a text prompt.
We evaluate all methods using LPIPS~\cite{zhang2018unreasonable}, CSD~\cite{somepalli2024measuring}, PSNR, and CLIP-T~\cite{hessel2021clipscore}.
LPIPS measures the perceptual difference between the generated image and the composite image within the region specified by the background mask.
CSD evaluates the style similarity between the generated region defined by the background mask and the background image.
PSNR evaluates background preservation by comparing the generated image with the original background over the region outside the background mask.
%CLIP-I compares the generated insertion region with the source object image, and 
CLIP-T measures the alignment between the generated image and the text prompt, computed on the entire image for the TF-ICON benchmark and on the inserted object's bounding box region for the AIComposer benchmark, as described in ~\cite{li2025aicomposer}.

\begin{figure}[t]
    \centering
    \setlength{\tabcolsep}{1pt}

    \begin{tabular}{@{}ccc@{}}
        \scriptsize\textbf{Input} &
        \scriptsize\textbf{w/o CLS Loss} &
        \scriptsize\textbf{w CLS Loss} \\[2pt]

        \includegraphics[width=0.32\columnwidth]
        {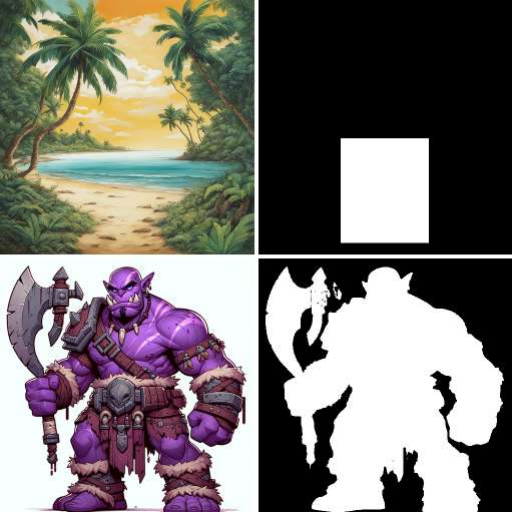} &

        \includegraphics[width=0.32\columnwidth]
        {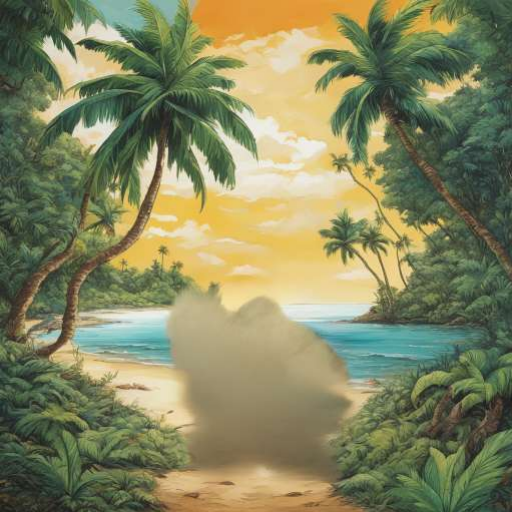} &

        \includegraphics[width=0.32\columnwidth]
        {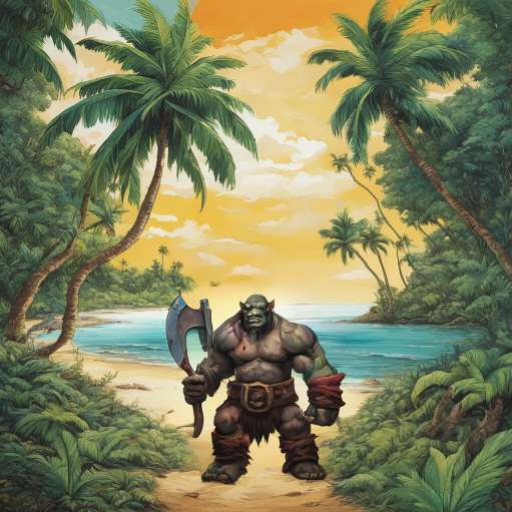}
    \end{tabular}

    \caption{Qualitative comparison with and
    without CLS-feature supervision. This example highlights
    the importance of jointly evaluating style consistency
    and foreground fidelity.
    }
    \vspace{-2mm}
    \label{fig:csd_failure}
\end{figure}

\subsection{Quantitative Comparison}
\label{sec:quantitative_comparison}

\cref{tab:quantitative_comparison} compares our method with existing methods in terms of inference time and composition quality.

\vspace{-0.75em}
\paragraph{Inference efficiency.}
Our method composes an image in 0.98 seconds, the fastest among all compared methods.
It is about $5\times$ faster than the fastest baseline, Paint by Example~\cite{yang2023paint}, and about $8\times$ and $20\times$ faster than the cross-domain composition methods AIComposer and TF-ICON, respectively.
This speed comes from replacing iterative inversion and many-step denoising with a single inversion pass followed by few-step sampling.
Background-referenced linear attention adds one generator forward pass per sampling step, yet the total time remains under one second; without it, our method takes 0.72 seconds.

\vspace{-0.75em}
\paragraph{Composition quality.}
Despite this substantially lower cost, our method remains competitive in composition quality.
On the TF-ICON cross-domain subset, our method achieves the best performance across nearly all metrics, except for those evaluating background preservation.
On the extended benchmark, our method achieves the best performance in terms of CLIP-T, while attaining competitive second-best results in LPIPS and CSD, closely following AIComposer, which achieves the best performance on these metrics.
As a result, \method achieves competitive or superior performance across most metrics and requires only $0.98$ seconds per image, approximately $8.4\times$ faster than AIComposer, despite slightly lower PSNR.

\begin{figure}[t]
    \centering
    \setlength{\tabcolsep}{1pt}
    \renewcommand{\arraystretch}{1.0}

    \begin{tabular}{@{}ccc@{}}
        \scriptsize\textbf{Input} &
        \scriptsize\textbf{Base} &
        \scriptsize\bfseries\shortstack{+ Background-Referenced\\Linear Attention} \\[1pt]

        % Row 1: Red car (327)
        \includegraphics[width=0.32\columnwidth]
        {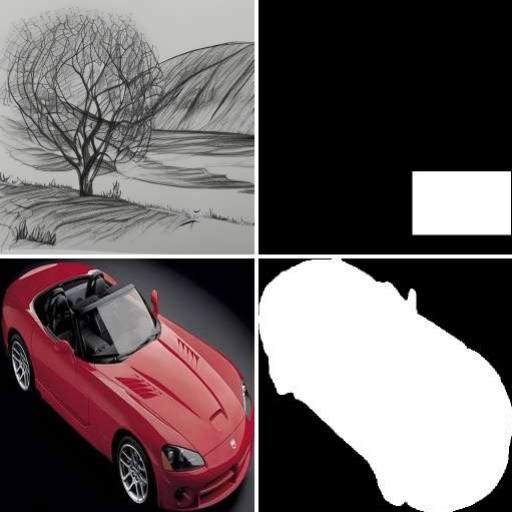} &
        \includegraphics[width=0.32\columnwidth]
        {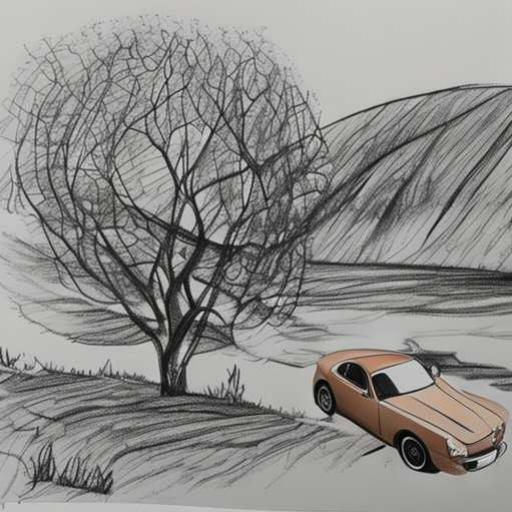} &
        \includegraphics[width=0.32\columnwidth]
        {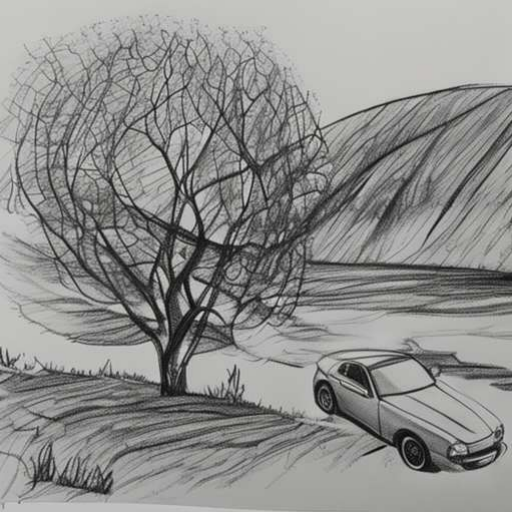} \\[2pt]
    \end{tabular}

    \caption{
    Compared with the base model with prompt dropout method, background-referenced
    linear attention reduces residual stylistic inconsistency
    between the foreground and background.
    }
    \vspace{-2mm}
    \label{fig:cumulative_components}
\end{figure}
\begin{table}[t]
      \centering
      \caption{
          Effect of background-referenced linear attention on the 
          extended benchmark.
      }
      \label{tab:component_ablation}
      \footnotesize
      \setlength{\tabcolsep}{3pt}
      \renewcommand{\arraystretch}{1.12}
      \resizebox{\columnwidth}{!}{
      \begin{tabular}{lccccc}
          \toprule
          Method
          & LPIPS$\downarrow$
          & CSD$\uparrow$
          & PSNR$\uparrow$
          & CLIP-T$\uparrow$ \\
          \midrule
          Base
          & \textbf{0.4234} 
          & 0.4444 
          & 28.43
          & 29.58 \\
          + Background-Referenced Linear Attention
          & 0.4445 
          & \textbf{0.5065} 
          & \textbf{28.51}
          & \textbf{29.70} \\
          \bottomrule
      \end{tabular}
      }
      \vspace{-2mm}
  \end{table}

\subsection{Ablation Studies}
\label{sec:ablation}

\paragraph{Training objectives.} \cref{tab:loss_ablation} evaluates the contribution of individual training objectives on the extended benchmark.
Removing structural supervision slightly worsens LPIPS and CLIP-T, with little change in CSD.
Removing appearance supervision yields a higher CSD score but substantially worsens LPIPS. 
As illustrated in \cref{fig:csd_failure}, this increase in measured style similarity can coincide with severe foreground degradation. Therefore, a high CSD score does not necessarily indicate successful style adaptation unless foreground fidelity and semantic alignment are sufficiently preserved, as assessed jointly by LPIPS and CLIP-T.
Removing Gaussian moment regularization also increases CSD while worsening LPIPS. % and CLIP-I.
Across all settings, PSNR remains relatively consistent compared to the other metrics.

\vspace{-0.75em} 
\paragraph{Background-referenced linear attention.}
\cref{tab:component_ablation} evaluates the cumulative effects of background-referenced linear attention.
Adding background-referenced linear attention increases CSD from 0.4444 to 0.5065 with only slightly worse LPIPS, indicating that it improves style consistency while largely preserving the foreground.

%% file: sec/5_conclusion.tex
\section{Conclusion}
In this paper, we proposed a novel one-step inversion model that directly predicts a noise latent for image composition, which is subsequently processed by a frozen few-step generator to produce a harmonized result. 
% To train this model, we constructed a synthetic dataset using a style-transfer model and employed supervision on the generated outputs, enabling effective training without ground-truth noise latents. 
To train this model, we constructed a synthetic dataset specifically designed for the cross-domain composition.
Using this dataset, we developed and trained the composition-aware one-step inversion network.
To handle large foreground-background style gaps, we incorporate blended sampling and attention injection to improve composition quality.
Our approach achieves competitive performance while substantially reducing inference time. 
These improvements can alleviate the computational burden of image composition in practical applications.
For future work, we seek to extend \method into a more generalizable one-step inversion framework capable of supporting a broader range of image editing tasks.

%% file: X_suppl.tex
\clearpage
\maketitlesupplementary

\section{Details about One-Step Inversion}

To construct the initial latent from the inversion transformer's flow matching output, we follow the TrigFlow parameterization used in SANA-Sprint~\cite{chen2025sana}.
We first define the TrigFlow trajectory and its corresponding velocity as
\begin{equation}
\begin{aligned}
    x_{t,\mathrm{Trig}}
    &= \cos(t_{\mathrm{Trig}})x_0
    + \sin(t_{\mathrm{Trig}})\epsilon_{\mathrm{Trig}}, \\
    v_{t,\mathrm{Trig}}
    &= \frac{d x_{t,\mathrm{Trig}}}{d t_{\mathrm{Trig}}} \\
    &= -\sin(t_{\mathrm{Trig}})x_0
    + \cos(t_{\mathrm{Trig}})\epsilon_{\mathrm{Trig}},
\end{aligned}
\label{eq:trigflow_trajectory}
\end{equation}
where $x_0$ denotes the clean endpoint of the TrigFlow trajectory in the $\sigma_d$-scaled coordinate system, $\epsilon_{\mathrm{Trig}} \sim \mathcal{N}(0,\sigma_d^2 \mathbf{I})$ denotes the noise endpoint, and $\sigma_d$ is the data-scale parameter.

By combining the trajectory and velocity equations, the noise endpoint can be recovered as
\begin{equation}
    \epsilon_{\mathrm{Trig}} = \sin(t_{\mathrm{Trig}})x_{t,\mathrm{Trig}}
      + \cos(t_{\mathrm{Trig}})v_{t,\mathrm{Trig}}.
    \label{eq:trigflow_noise_recovery}
\end{equation}

In particular, at $t_{\mathrm{Trig}}=0$, this relation reduces to
\begin{equation}
    \epsilon_{\mathrm{Trig}} = v_{0,\mathrm{Trig}}.
    \label{eq:trigflow_initial_velocity}
\end{equation}

To estimate this velocity($v_{0,\mathrm{Trig}}$) from the inversion transformer output, we use the Flow Matching-to-TrigFlow conversion of SANA-Sprint.
The corresponding timestep and input transformations are
\begin{equation}
\begin{aligned}
    t_{\mathrm{FM}}
    &=
    \frac{\sin(t_{\mathrm{Trig}})}
    {\sin(t_{\mathrm{Trig}})+\cos(t_{\mathrm{Trig}})},\\
    x_{t,\mathrm{FM}}
    &=
    \lambda(t_{\mathrm{FM}})
    \frac{x_{t,\mathrm{Trig}}}{\sigma_d},
\end{aligned}
\label{eq:trigflow_input_conversion}
\end{equation}
where
\begin{equation}
    \lambda(t_{\mathrm{FM}})
    =
    \sqrt{t_{\mathrm{FM}}^2+(1-t_{\mathrm{FM}})^2}.
\end{equation}

The corresponding TrigFlow velocity estimate is obtained by transforming the flow matching prediction:
\begin{equation}
\resizebox{0.88\columnwidth}{!}{$\displaystyle
\begin{aligned}
\frac{\hat v_{t,\mathrm{Trig}}}{\sigma_d}
&= \frac{1}{\lambda(t_{\mathrm{FM}})}
\Bigl[
(1-2t_{\mathrm{FM}})x_{t,\mathrm{FM}}\\
&\quad+
(1-2t_{\mathrm{FM}}+2t_{\mathrm{FM}}^2)
f_{\theta}(x_{t,\mathrm{FM}},t_{\mathrm{FM}};m,d_{\mathrm{fg}})
\Bigr].
\end{aligned}
$}
\label{eq:trigflow_velocity_conversion}
\end{equation}

For image composition, we set the clean endpoint of the TrigFlow trajectory to $x_0=\sigma_d z_{\mathrm{mix}}$.
We evaluate the inversion transformer at $t_{\mathrm{FM}}=0$, corresponding to $t_{\mathrm{Trig}}=0$ and $\lambda(0)=1$.
Consequently, the flow matching input becomes $x_{0,\mathrm{FM}}=z_{\mathrm{mix}}$.
Denoting the inversion transformer's output by $r_{\theta}=f_{\theta}(z_{\mathrm{mix}},0;m,d_{\mathrm{fg}})$, we obtain the estimated TrigFlow velocity as

\begin{equation}
    \frac{\hat v_{0,\mathrm{Trig}}}{\sigma_d}
    = z_{\mathrm{mix}} + r_{\theta}.
    \label{eq:inversion_initial_velocity}
\end{equation}

We use the predicted velocity $\hat v_{0,\mathrm{Trig}}$ to estimate the noise endpoint and construct a TrigFlow trajectory with $x_0=\sigma_d z_{\mathrm{mix}}$.
Evaluating this trajectory at $t_{\mathrm{Trig}}=t_{\max}$ and normalizing by $\sigma_d$ yields the task-specific initial latent:
\begin{equation}
\resizebox{0.90\columnwidth}{!}{$\displaystyle
\begin{aligned}
\hat x_{T,\mathrm{Trig}}
&= \cos(t_{\max})\sigma_d z_{\mathrm{mix}}
+ \sin(t_{\max})\hat v_{0,\mathrm{Trig}},\\
\hat z_T
&= \frac{\hat x_{T,\mathrm{Trig}}}{\sigma_d}\\
&= \cos(t_{\max})z_{\mathrm{mix}}
+ \sin(t_{\max})(z_{\mathrm{mix}}+r_\theta).
\end{aligned}
$}
\label{eq:initial_latent}
\end{equation}
This deterministic conversion, together with the inversion transformer $f_\theta$, defines the one-step inversion mapping $\hat z_T=F_\theta(z_{\mathrm{mix}},m,d_{\mathrm{fg}})$.
Since $t_{\max}\approx\pi/2$, we obtain $\hat z_T\approx z_{\mathrm{mix}}+r_\theta$ without additional network evaluations.

\section{Additional Ablations}
\paragraph{Loss weights.}
Table~\ref{tab:loss_weight_ablation} examines the effects of varying individual loss weights on the extended benchmark.
Increasing $\lambda_{\mathrm{struct}}$ from 10 to 100 improves LPIPS, while a further increase to 500 provides no additional improvement.
For $\lambda_{\mathrm{mom}}$, increasing the weight from 0.1 to 0.5 improves LPIPS and CLIP-T at the expense of CSD, consistent with the reduced foreground distortions observed in the main paper.
Increasing the weight further to 1.0 yields no additional improvement in LPIPS or CLIP-T.
Increasing $\lambda_{\mathrm{app}}$ from 0.1 to 2 improves LPIPS and CLIP-T, although CSD decreases.
A further increase to 4 improves CLIP-T but worsens LPIPS and CSD.
We therefore select $\lambda_{\mathrm{struct}}=100$, $\lambda_{\mathrm{app}}=2$, and $\lambda_{\mathrm{mom}}=0.5$ to balance foreground preservation and style consistency.

\begin{table}[t]
      \centering
      \caption{
          Sensitivity analysis of loss weights on the extended benchmark.
          Each block varies one weight while fixing the others
          at $\lambda_{\mathrm{rec}}=1$,
          $\lambda_{\mathrm{struct}}=100$,
          $\lambda_{\mathrm{app}}=1$, and
          $\lambda_{\mathrm{mom}}=0.5$.
          Bold indicates the best result within each block.
      }
      \label{tab:loss_weight_ablation}
      \footnotesize
      \renewcommand{\arraystretch}{1.12}
      \resizebox{\columnwidth}{!}{
      \begin{tabular}{llcccc}
          \toprule
          Weight & Value
          & LPIPS$\downarrow$
          & CSD$\uparrow$
          & PSNR$\uparrow$
          & CLIP-T$\uparrow$ \\
          \midrule
          $\lambda_{\mathrm{struct}}$ & 10
          & 0.4450 
          & \textbf{0.4517} 
          & \textbf{28.45}
          & 28.98 \\
          & 100
          & \textbf{0.4355} 
          & 0.4503 
          & \textbf{28.45}
          & \textbf{29.11} \\
          & 500
          & 0.4410 
          & 0.4486 
          & 28.41
          & 28.99 \\
          \midrule
          $\lambda_{\mathrm{mom}}$ & 0.1
          & 0.4879 
          & \textbf{0.4934} 
          & 28.40
          & 28.32 \\
          & 0.5
          & \textbf{0.4355} 
          & 0.4503 
          & 28.45
          & \textbf{29.11} \\
          & 1.0
          & 0.4374 
          & 0.4517 
          & \textbf{28.50}
          & 28.88 \\
          \midrule
          $\lambda_{\mathrm{app}}$ 
          & 0.1
          & 0.4782 
          & \textbf{0.4781} 
          & \textbf{28.49}
          & 27.57 \\
          & 1.0
          & 0.4355 
          & 0.4503 
          & 28.45
          & 29.11 \\
          & 2.0
          & \textbf{0.4316} 
          & 0.4479 
          & 28.41
          & 29.44 \\
          & 4.0
          & 0.4391 
          & 0.4430 
          & 28.42
          & \textbf{29.59} \\
          \bottomrule
      \end{tabular}
      }
\end{table}

\paragraph{Prompt dropout.}
Table~\ref{tab:prompt_dropout_ablation} compares the results with and without prompt dropout.
During training the one-step inversion network, the text input is replaced with a null prompt with a probability of 0.3.
This slightly improves LPIPS, PSNR, and CLIP-T, with a marginal decrease in CSD.

\begin{table}[t]
      \centering
      \caption{
          Effect of prompt dropout on the 
          extended benchmark.
          Loss weights are fixed as $\lambda_{\mathrm{rec}}=1$,
          $\lambda_{\mathrm{struct}}=100$,
          $\lambda_{\mathrm{app}}=2$, and
          $\lambda_{\mathrm{mom}}=0.5$.
           The w/o prompt dropout setting corresponds to the last row of Table~2 in the main paper,
           and the w/ prompt dropout setting corresponds to Base in Table~3 of the main paper.
      }
      \label{tab:prompt_dropout_ablation}
      \footnotesize
      \renewcommand{\arraystretch}{1.12}
      \resizebox{\columnwidth}{!}{
      \begin{tabular}{lcccc}
          \toprule
          Method
          & LPIPS$\downarrow$
          & CSD$\uparrow$
          & PSNR$\uparrow$
          & CLIP-T$\uparrow$ \\
          \midrule
          w/o prompt dropout
          & 0.4316 
          & \textbf{0.4479} 
          & 28.41
          & 29.44 \\
          w/ prompt dropout
          & \textbf{0.4234} 
          & 0.4444 
          & \textbf{28.43}
          & \textbf{29.58} \\
          \bottomrule
      \end{tabular}
      }
  \end{table}

\paragraph{Attention temperature.}
Style Injection in Diffusion~\cite{chung2024style} introduces attention temperature scaling to address overly smooth attention maps caused by reduced similarity between query and key features from unrelated content and style images.
We adapt this technique to our linear attention by raising the query--key similarities to a power $\tau$ before normalization, which requires additional pairwise similarity computation.
However, temperature scaling did not yield consistent improvements across datasets.
Unlike style transfer, the composite and background images in our task share most of their spatial structure and appearance outside the inserted object.
This difference may explain why additional temperature scaling provides limited benefits for image composition.

\begin{table}[t]
\centering
\caption{Quantitative comparison on the TF-ICON benchmark (same-domain). Best and second-best results are shown in \textbf{bold} and \underline{underlined}, respectively.}
\label{tab:tficon_same_domain}
\resizebox{\columnwidth}{!}{%
\begin{tabular}{lcccc}
\toprule
Method
& LPIPS$_{\mathrm{bg}}\downarrow$ & LPIPS$_{\mathrm{fg}}\downarrow$
& CLIP-I$\uparrow$ & CLIP-T$\uparrow$ \\
\midrule
Blended Latent Diffusion~\cite{avrahami2023blended}
& 0.1260             & 0.7951             & 67.58              & 25.96 \\
Paint by Example~\cite{yang2023paint}
& 0.1172             & 0.7306             & 80.74              & 29.39             \\
AnyDoor~\cite{chen2024anydoor}
& \textbf{0.0795}    & 0.6658             & \textbf{86.72}     & 30.32             \\
TF-ICON~\cite{lu2023tf}
& 0.1323             & \textbf{0.6017}    & \underline{84.45}  & \underline{30.72}             \\
AIComposer~\cite{li2025aicomposer}
& 0.0865             & \underline{0.6657}             & 81.77              & 30.48             \\
\midrule
\textbf{Ours}
& \underline{0.0812} & 0.6726             & 81.50              & \textbf{30.85}    \\
\bottomrule
\end{tabular}%
}
\end{table}
\section{Additional Results}
In addition to demonstrating the effectiveness of our method in the cross-domain setting, we also evaluate its performance in the same-domain setting.
Table~\ref{tab:tficon_same_domain} evaluates our method on the same-domain setting of the TF-ICON benchmark.
Our method achieves the best performance in terms of CLIP-T while demonstrating competitive results across the remaining metrics.
These results demonstrate the robustness of our method across diverse domains in image composition while maximizing inference efficiency.

% ======================================
% Qualitative Comparison Macros
% ======================================

\newlength{\SuppQualSize}

% Image cell
\newcommand{\SuppQualCell}[1]{%
    \parbox[c][\SuppQualSize][c]{\SuppQualSize}{%
        \centering
        \includegraphics[
            width=\SuppQualSize,
            height=\SuppQualSize,
            keepaspectratio
        ]{figures/qualitive_figures/#1.pdf}%
    }%
}

% Image row: Input + 5 Baselines + Ours
\newcommand{\SuppQualRow}[1]{%
    \SuppQualCell{data_comp/#1-compressed} &%
    \SuppQualCell{bld/#1_bld-compressed} &%
    \SuppQualCell{paint_by_example/#1_Paint-by-example-compressed} &%
    \SuppQualCell{anydoor/#1_anydoor-compressed} &%
    \SuppQualCell{tf-icon/#1_tf-icon-compressed} &%
    \SuppQualCell{ai-composer/#1_ai-composer-compressed} &%
    \SuppQualCell{ours/#1_ours-compressed} \\[1pt]
}

% Column headers
\newcommand{\SuppQualHeader}{%
    \shortstack[c]{\textbf{Input}} &%
    \shortstack[c]{\textbf{Blended Latent}\\\textbf{Diffusion}} &%
    \shortstack[c]{\textbf{Paint by}\\\textbf{Example}} &%
    \shortstack[c]{\textbf{AnyDoor}} &%
    \shortstack[c]{\textbf{TF-ICON}} &%
    \shortstack[c]{\textbf{AIComposer}} &%
    \shortstack[c]{\textbf{Ours}} \\[3pt]
}

% ======================================
% Additional Qualitative Results
% ======================================

\section{Additional Qualitative Results}

\begin{figure*}[p]
    \centering
    \setlength{\SuppQualSize}{0.136\textwidth}
    \setlength{\tabcolsep}{1pt}
    \scriptsize

    \begin{tabular}{@{}ccccccc@{}}
        \SuppQualHeader
        \SuppQualRow{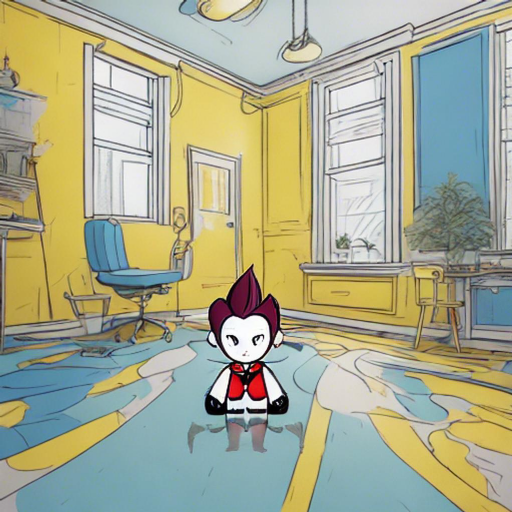}
        \SuppQualRow{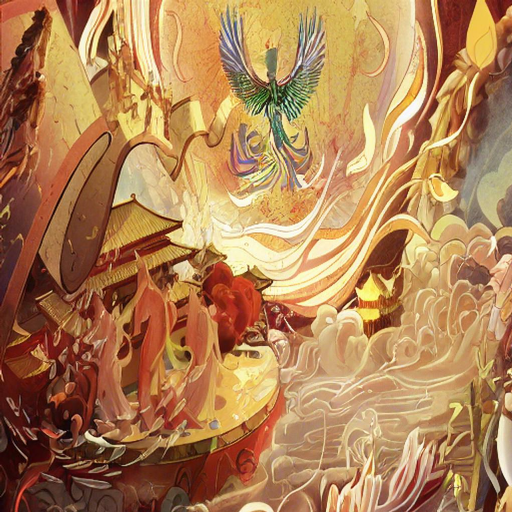}
        \SuppQualRow{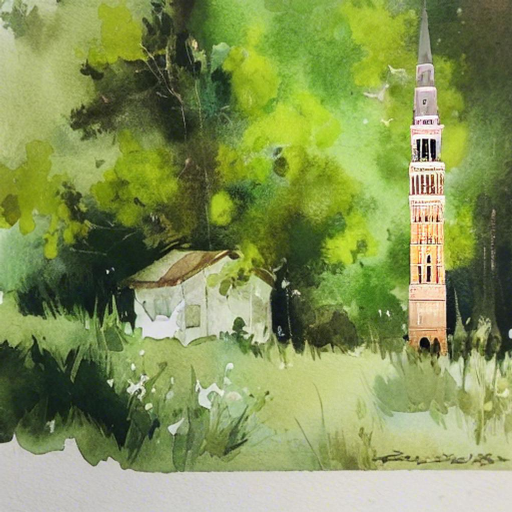}
        \SuppQualRow{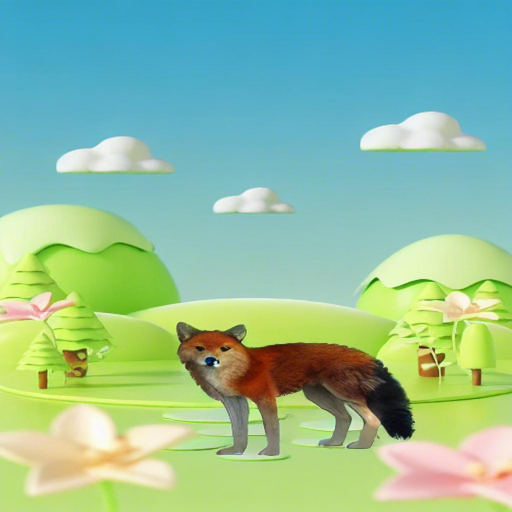}
        \SuppQualRow{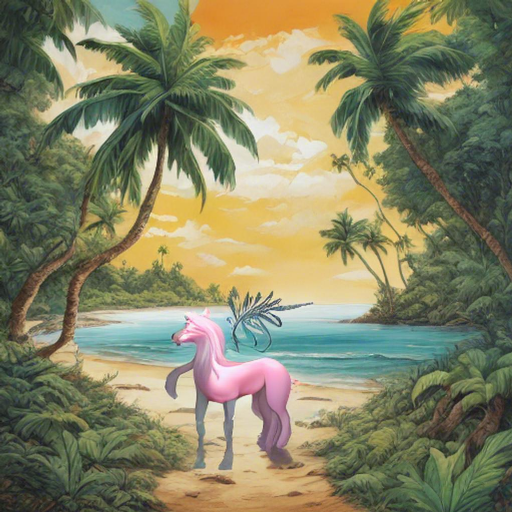}
        \SuppQualRow{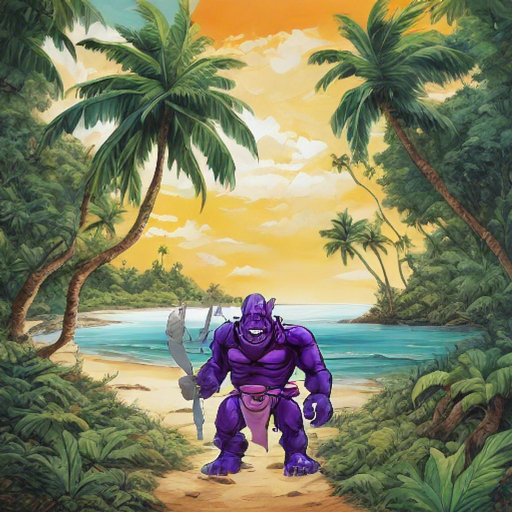}
    \end{tabular}

    \caption{
        Additional qualitative comparison results.
    }
    \label{fig:qual_results_1}
\end{figure*}

\begin{figure*}[p]
    \centering
    \setlength{\SuppQualSize}{0.136\textwidth}
    \setlength{\tabcolsep}{1pt}
    \scriptsize

    \begin{tabular}{@{}ccccccc@{}}
        \SuppQualHeader
        \SuppQualRow{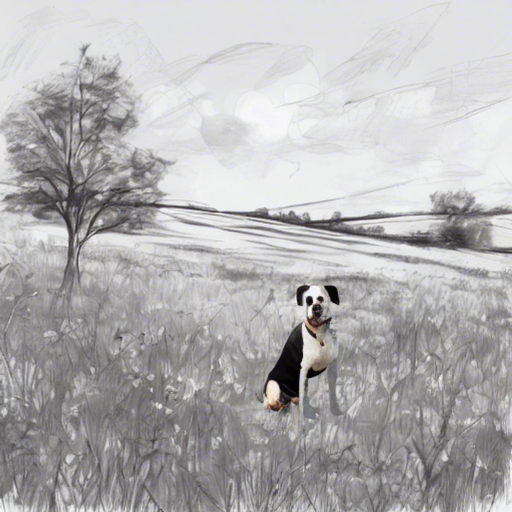}
        \SuppQualRow{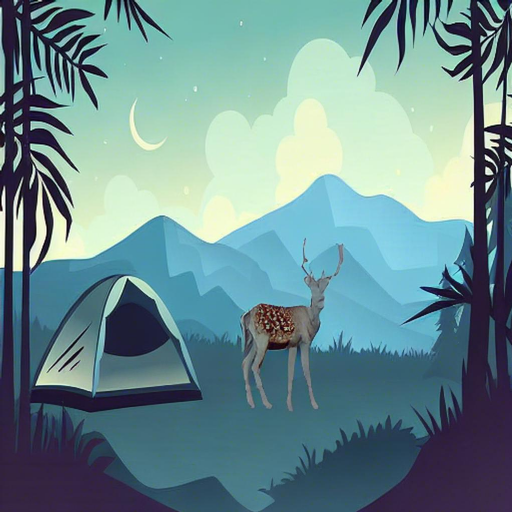}
        \SuppQualRow{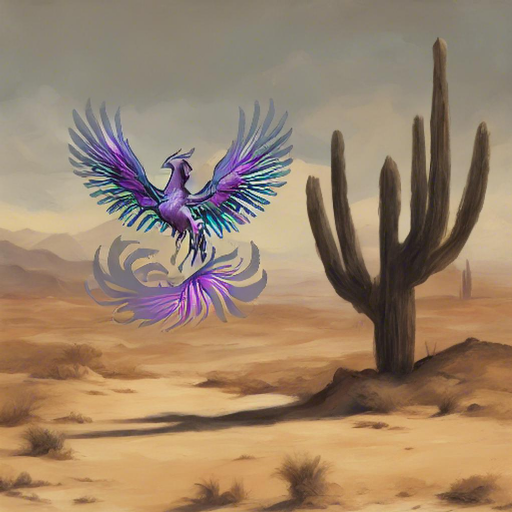}
        \SuppQualRow{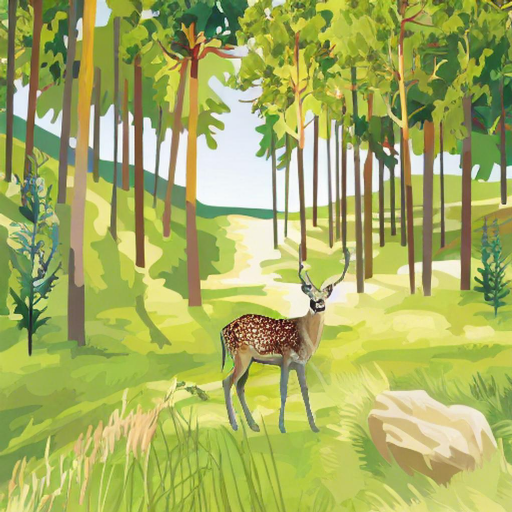}
        \SuppQualRow{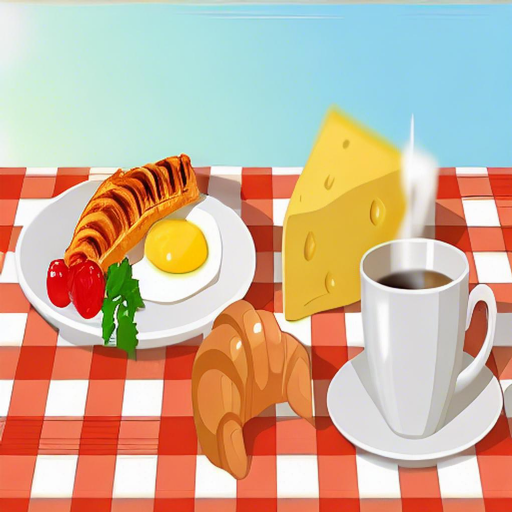}
        \SuppQualRow{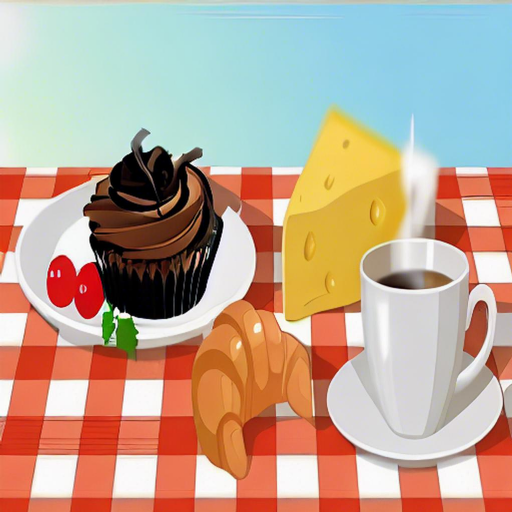}
    \end{tabular}

    \caption{
        Additional qualitative comparison results (continued).
    }
    \label{fig:qual_results_2}
\end{figure*}

\begin{figure*}[p]
    \centering
    \setlength{\SuppQualSize}{0.136\textwidth}
    \setlength{\tabcolsep}{1pt}
    \scriptsize

    \begin{tabular}{@{}ccccccc@{}}
        \SuppQualHeader
        \SuppQualRow{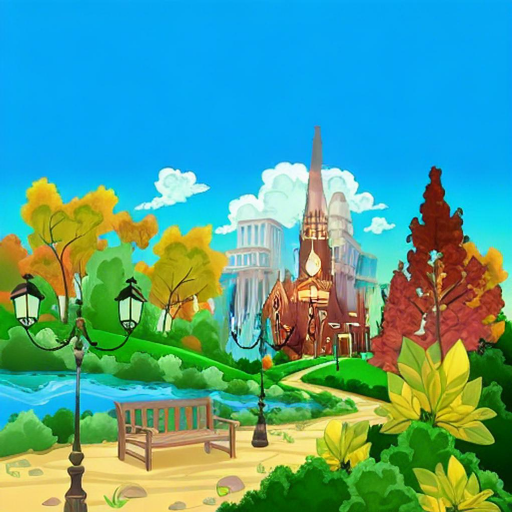}
        \SuppQualRow{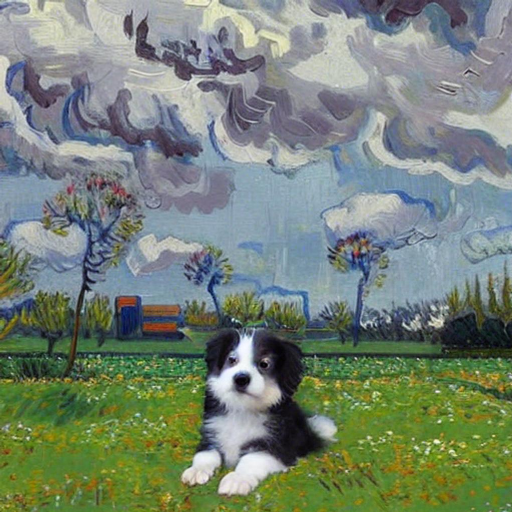}
        \SuppQualRow{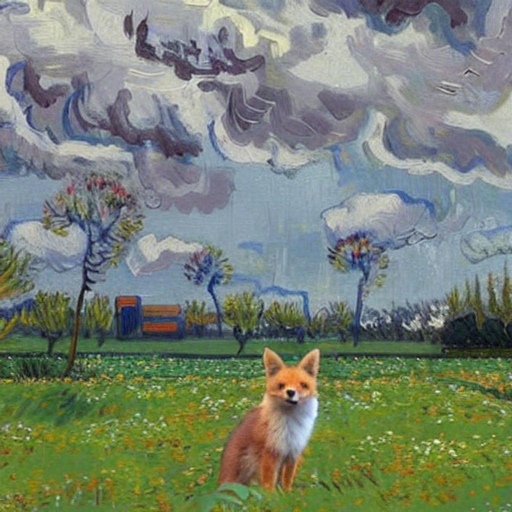}
        \SuppQualRow{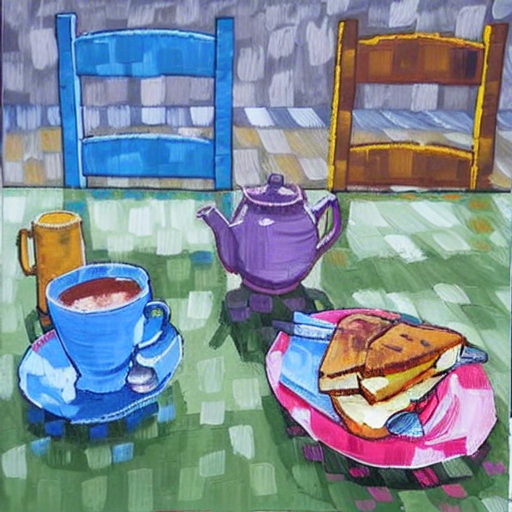}
        \SuppQualRow{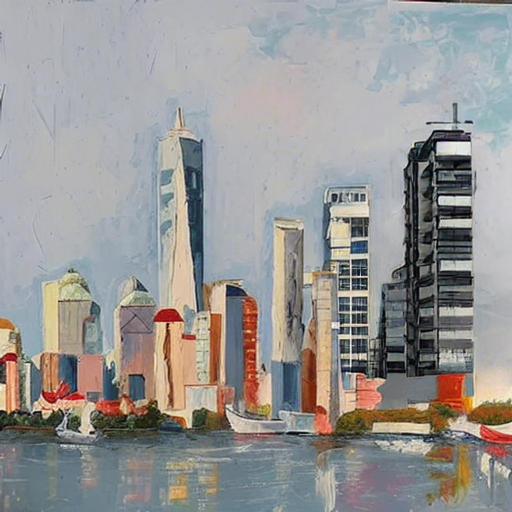}
    \end{tabular}

    \caption{
        Additional qualitative comparison results (continued).
    }
    \label{fig:qual_results_3}
\end{figure*}

\begin{figure*}[p]
    \centering
    \setlength{\SuppQualSize}{0.136\textwidth}
    \setlength{\tabcolsep}{1pt}
    \scriptsize

    \begin{tabular}{@{}ccccccc@{}}
        \SuppQualHeader
        \SuppQualRow{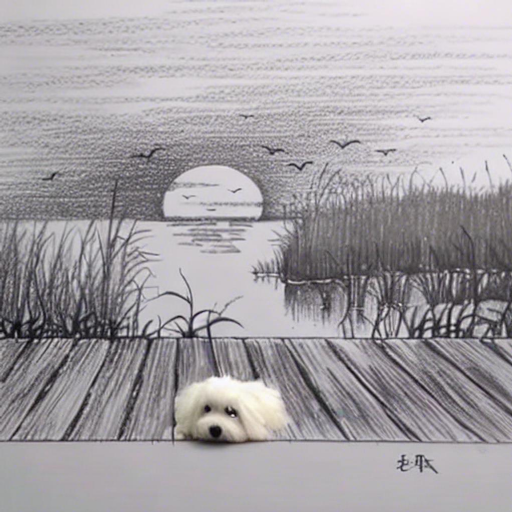}
        \SuppQualRow{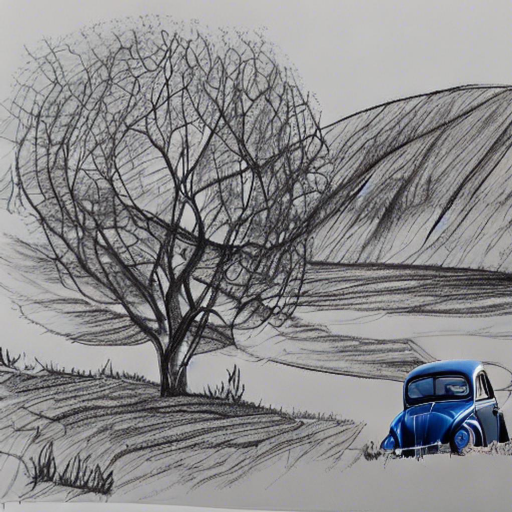}
        \SuppQualRow{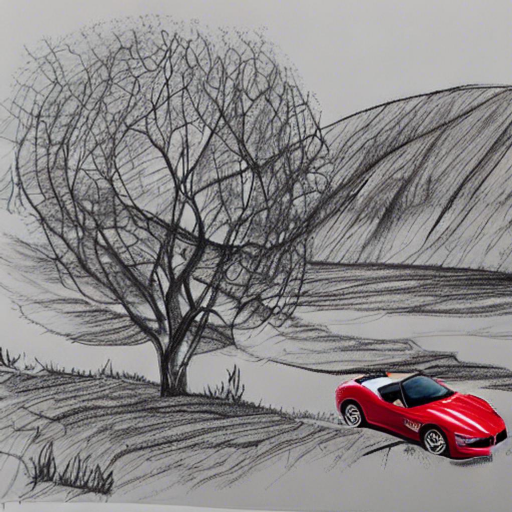}
        \SuppQualRow{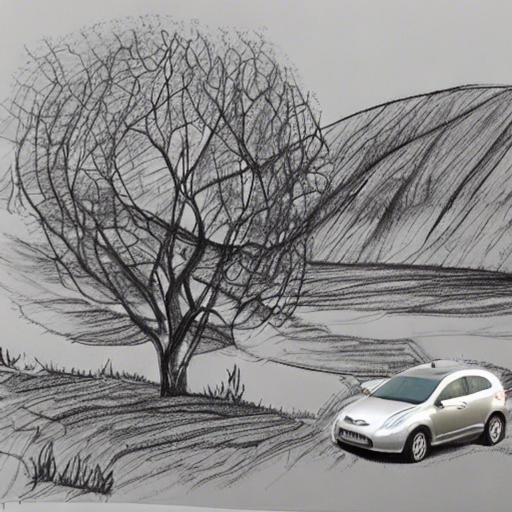}
        \SuppQualRow{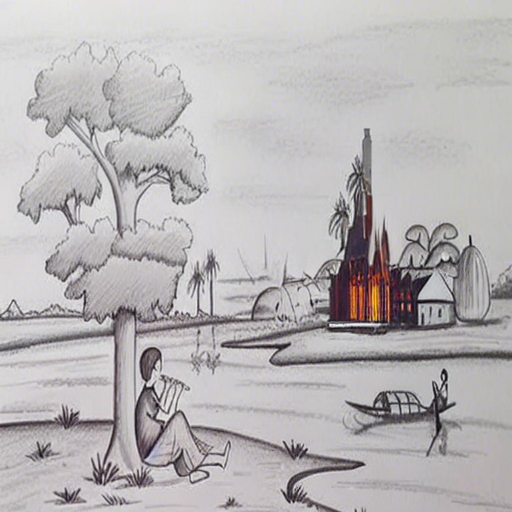}
    \end{tabular}

    \caption{
        Additional qualitative comparison results (continued).
    }
    \label{fig:qual_results_4}
\end{figure*}

We provide additional qualitative comparisons with
Blended Latent Diffusion~\cite{avrahami2023blended},
Paint by Example~\cite{yang2023paint},
AnyDoor~\cite{chen2024anydoor},
TF-ICON~\cite{lu2023tf}, and
AIComposer~\cite{li2025aicomposer}
in Figs.~\ref{fig:qual_results_1}--\ref{fig:qual_results_4}.

% ======================================
% Figure 1 - 6 Samples
% ======================================

% ======================================
% Figure 2 - 6 Samples
% ======================================

% ======================================
% Figure 3 - 5 Samples
% ======================================

% ======================================
% Figure 4 - 5 Samples
% ======================================

\clearpage